\documentclass{article} 
\usepackage{iclr2027_conference,times}
\iclrfinalcopy

\usepackage{amsmath,amsfonts,bm}

\def\eqref#1{equation~\ref{#1}}

\def\1{\bm{1}}

\DeclareMathAlphabet{\mathsfit}{\encodingdefault}{\sfdefault}{m}{sl}
\SetMathAlphabet{\mathsfit}{bold}{\encodingdefault}{\sfdefault}{bx}{n}

\usepackage{hyperref}
\usepackage{url}

\usepackage{graphicx}
\usepackage{subcaption}
\usepackage{booktabs}
\usepackage{multirow} 
\usepackage{xcolor}

\usepackage{pgf}        
\usepackage{tikz}       
\usepackage{amsthm}
\usepackage{textcomp}
\usepackage{amsmath,amssymb,amsfonts}
\usepackage{algorithmic}
\usepackage{wrapfig}
\usepackage{algorithm}
\definecolor{softred}{RGB}{235, 200, 227}
\definecolor{softblue}{RGB}{200, 223, 247}
\definecolor{softorange}{RGB}{244, 217, 209}
\definecolor{softpurple}{RGB}{197, 197, 232}

\newcommand{\databarRatio}[2][gray!30]{%
  \if\relax\detokenize{#2}\relax
    \makebox[1.8cm][l]{-} 
  \else
    \pgfmathsetmacro{\barwidth}{#2/1.0*1.8}%
    {\color{#1}\rule{\barwidth cm}{1.6ex}}%
    \hspace*{-\barwidth cm}%
    \makebox[1.8cm][l]{#2}%
  \fi
}

\newcommand{\databarPSNR}[2][gray!30]{%
  \if\relax\detokenize{#2}\relax
    \makebox[1.8cm][l]{-}
  \else
    \pgfmathsetmacro{\barwidth}{#2/45.0*1.8}%
    {\color{#1}\rule{\barwidth cm}{1.6ex}}%
    \hspace*{-\barwidth cm}%
    \makebox[1.8cm][l]{#2}%
  \fi
}

\newcommand{\databarSNR}[2][gray!30]{%
  \if\relax\detokenize{#2}\relax
    \makebox[1.8cm][l]{-}
  \else
    \pgfmathsetmacro{\barwidth}{#2/20.0*1.8}%
    \pgfmathsetmacro{\safeBarwidth}{min(\barwidth, 1.8)}%
    {\color{#1}\rule{\safeBarwidth cm}{1.6ex}}%
    \hspace*{-\safeBarwidth cm}%
    \makebox[1.8cm][l]{#2}%
  \fi
}

\title{Continuous Syndrome Forensics for Proactive Image Manipulation Localization and Reconstruction}

\author{%
\textbf{Haonan An\textsuperscript{1}, Yihang Tao\textsuperscript{1}, Yebin Zheng\textsuperscript{2}, Zihan Fang\textsuperscript{1},} \\
\textbf{Guang Hua\textsuperscript{2}, Hangcheng Cao\textsuperscript{1}, Guowen Xu\textsuperscript{3}, Yuguang Fang\textsuperscript{1}} \\[4pt]
\textsuperscript{1}City University of Hong Kong, Hong Kong, China \\
\textsuperscript{2}Singapore Institute of Technology, Singapore \\
\textsuperscript{3}University of Electronic Science and Technology of China, Chengdu, China \\[4pt]
\texttt{\{haonanan2-c, yihang.tommy, zihanfang3-c\}@my.cityu.edu.hk}, \\
\texttt{\{hangccao, my.fang\}@cityu.edu.hk}, \\
\texttt{yebinzheng001@gmail.com}, \texttt{ghua@ieee.org}, \texttt{guowen.xu@uestc.edu.cn}
}

\begin{document}

\maketitle

\begin{abstract}
The proliferation of generative AI motivates proactive image forensics capable of accurately localizing manipulations and reconstructing visually plausible semantic content. However, existing proactive defenses primarily rely on empirical deep learning, lacking principled algebraic foundations and remaining fragile under global distortions. While classical coding theories offer rigorous paradigms, their direct adaptation to natural images is non-trivial: finite-field error-correction codes are not directly applicable to continuous-valued pixels without discretization, and tools like classical compressive sensing commonly require strict global sparsity that fails under large-area edits, alongside dense linear projections that degrade visual quality. To bridge this gap, we propose Continuous Syndrome Forensics (CSF), which extends syndrome-based verification to the continuous spatial domain. By imposing block-wise algebraic invariants, CSF introduces an algebraically structured formulation for tamper localization without global sparse-recovery optimization. Although it is effective for small edits, directly applying CSF to natural images suffers from host self-interference and remains underdetermined under large-area manipulations. To address these challenges, we further introduce SyndromeMark, a network-augmented framework. SyndromeMark leverages the continuous syndrome residual proposed in CSF as an algebraically anchored spatial prior to guide both localization and reconstruction. Specifically, this prior enables a localization network to separate tampering from host-texture leakage, while guiding a reconstruction network to synthesize contextually plausible content consistent with the algebraic constraint. Extensive evaluations show that SyndromeMark improves robustness over the evaluated general proactive baselines under severe post-processing distortions, supports both localization and semantic reconstruction, and remains resilient in the adaptive surrogate setting.
\end{abstract}

\addtocontents{toc}{\protect\setcounter{tocdepth}{0}}
\section{Introduction}
\label{sec:intro}
The rapid proliferation of generative AI has lowered the barrier for realistic image manipulation \citep{nightingale2022ai, frank2024representative} and led to a severe trust crisis in digital media \citep{chesney2019deep, fallis2021epistemic}. For example, recent sophisticated deepfake attacks have already bypassed corporate visual authentication to cause a \$25 million financial loss \citep{chen2024deepfake}. In critical domains where digital images serve as the primary source of evidence, adversaries are increasingly capable of deploying localized semantic tampering to subvert sensitive decision processes, such as injecting false lesions into medical scans or fabricating legal evidence \citep{mirsky2019ct}.

To counter this threat, traditional passive forensics primarily focus on detecting and localizing manipulated content by analyzing abnormal visual traces \citep{Passive_VisualArtifacts, PassiveSida, sheng2026weakly, PassiveRelayformer}, local noise inconsistencies \citep{Passive_NoiseInconsis, PassiveMVSSNet, PassiveHiFiNet, li2025m2rl}, and resolution discrepancies \citep{Passive_Reso_disc, tan2024rethinking, albarqawi2026vigtext}. While modern passive localizers improve distortion resilience, classical methods still degrade under post-processing like JPEG compression; moreover, passive detectors rely on manipulation types seen during training rather than a universal prior, and even successful detection provides only an alarm without a rescue (lacking ownership verification and recovery), often forcing asset discard~\citep{chesney2019deep}.

To address this limitation, proactive defenses have emerged to embed extra redundancy directly into host images via deep watermarking, thereby reducing the reliance on natural inconsistencies \citep{BaselineEditGuard, BaselineOmniGuard, ProactiveImmune, ProactiveImmunePlus, ProactiveRecoverMark}. While this paradigm enables manipulation localization and, in some cases, content reconstruction, existing methods typically rely on neural networks to empirically detect local degradations within the embedded watermark to identify tampered regions, lacking a principled algebraic binding between the visual semantics and the embedded protection. Consequently, when a protected image is subjected to global distortions like Gaussian noise, the widespread degradation of the watermark confuses the network, causing it to misinterpret the global distortion as malicious tampering, triggering catastrophic false positives.

Fortunately, we find that classical coding theories provide mathematical tools that can theoretically address the vulnerabilities of purely empirical proactive defenses. For instance, error correction codes in digital communications \citep{lin2001error} provide algebraic mechanisms for exact error correction under code-dependent assumptions and error budgets, yet they are not directly suited to raw continuous-valued image pixels without discretization. While real-valued compressive sensing \citep{donoho2006compressed} provides a continuous theoretical framework, its direct adaptation to images faces two critical bottlenecks. 1) First, satisfying its theoretical guarantees (e.g., the Restricted Isometry Property (RIP)) typically necessitates dense projection matrices, which introduce severe global interference and unacceptably degrade the visual fidelity of the host image. 2) Second, it requires a strict global sparsity assumption that can be violated by practical large-area image manipulations. 

To bridge this gap, we propose a comprehensive proactive forensic paradigm that synergizes rigorous algebraic constraints with the capacity of deep neural networks. Specifically, our methodology consists of two core components:

 \textbf{Continuous Syndrome Forensics (CSF):} Extending syndrome verification from error-correction codes to the continuous spatial domain, CSF accommodates real-valued pixels by binding the host image and watermark message via an \textit{\textbf{algebraic invariant}} using a sparse block-diagonal semi-orthogonal matrix.
During verification, localized manipulations outside the projection null spaces induce block-local syndrome responses, providing localization cues when sufficiently strong relative to embedding mismatch and external distortions.
 In addition, CSF directly resolves the bottlenecks of compressive sensing: the localized projection preserves visual fidelity, while the distinct energy anomaly pinpoints manipulated regions, bypassing the need for intractable global optimization (such as $\ell_1$-minimization) and broad sparsity assumptions for manipulations.

\textbf{SyndromeMark:} We note that directly applying CSF to natural images faces two practical limitations: host self-interference, where high-frequency textures leak into the syndrome residual and obscure tampering anomalies, and underdetermined semantic reconstruction in large tampered regions. To resolve both, we introduce SyndromeMark, a network-augmented framework guided by the algebraic constraints of CSF rather than pure empirical fitting. Specifically, using the continuous syndrome residual as an algebraically-anchored spatial prior, a localization network improves discrimination between tampering responses and host-texture leakage, while a reconstruction network is conditioned on the localization mask and unmanipulated context to synthesize visually plausible content, improving consistency with the algebraic constraints.

Extensive experiments confirm the indispensable role of the CSF-derived syndrome residual. Trained exclusively on synthetic images, our framework generalizes to unseen natural datasets (e.g., PASCAL VOC \citep{Dataset:PASCAL} and CelebA \citep{Dataset:CelebA}) without fine-tuning. While domain-specialized baselines (such as face-specific RecoverMark \citep{ProactiveRecoverMark}) or purely passive models (such as RelayFormer \citep{PassiveRelayformer}) achieve higher localization F1 in specific regimes, SyndromeMark operates as a universal, zero-shot proactive framework that jointly provides robust tamper localization, ownership verification, and high-PSNR, algebraically consistent semantic reconstruction across diverse adversarial edits (e.g., splicing, copy-move, and deepfakes) and severe global distortions. Furthermore, robustness against adaptive surrogate attacks validates the resilience of our algebraic invariant. Ultimately, by synergizing rigorous algebraic constraints with the semantic capacity of deep neural networks, we believe our proposed methods establish a new paradigm for proactive image forensics.


\section{Related Work}
\label{sec:related}
We provide a brief overview of related literature here. A comprehensive discussion detailing the background and more related work is available in Appendix~\ref{appx:related_work}.

\textbf{Proactive Image Forensics.} Proactive defenses embed extra redundancy directly into host images via deep watermarking to enable manipulation localization and content reconstruction. However, these approaches exhibit several vulnerabilities. Frameworks focusing solely on localization, including EditGuard \citep{BaselineEditGuard} and OmniGuard \citep{BaselineOmniGuard}, lack reconstruction capabilities and remain vulnerable to common image processing operations like JPEG compression. Conversely, methods capable of content reconstruction, such as Imuge \citep{ProactiveImmune} and Imuge+ \citep{ProactiveImmunePlus}, are built upon fragile watermarks, causing the subsequent reconstruction process to fail under similar post-processing. While recent frameworks like RecoverMark~\citep{ProactiveRecoverMark} attempt to address robustness, they rely on a strong assumption that the image background remains nearly unperturbed, restricting their practical applicability. More importantly, these approaches lack a principled algebraic binding, leaving unconstrained neural networks highly vulnerable to global distortions where they struggle to differentiate malicious structural tampering from global energy-bounded noise.

\textbf{Error Correction and Compressive Sensing.} Our theoretical formulation is inspired by Systematic Linear Block Codes (SLBC) \citep{lin2001error}, a primary category of error correction codes. SLBC embeds a parity-check constraint to compute a syndrome, which effectively isolates sparse errors from the systematic message. However, discrete SLBC treats any continuous pixel variation as a hard bit-flip, making it highly fragile to energy-bounded distortions like JPEG compression. While real-valued compressive sensing \citep{donoho2006compressed} extends error correction to the continuous domain, its generic encoding mechanisms typically require dense projection matrices that severely degrade the visual fidelity of host images. Furthermore, it relies on a strict global sparsity assumption that practical large-area semantic manipulations routinely violate. These theoretical and physical gaps directly motivate our development of Continuous Syndrome Forensics.

\section{Problem Formulation and Operational Setting}
\label{sec:system_model}

To establish a mathematical foundation for proactive image forensics, we formulate the manipulation localization and content reconstruction tasks as a continuous real-valued error correction problem. The foundation of this framework relies on embedding a continuous algebraic invariant into the host image, which serves as a deterministic algebraic anchor for subsequent forensic analysis.

\subsection{Mathematical Foundation}
\label{sec:problem_formulation}

Let the original host image be flattened into a vector $I_{ori} \in \mathbb{R}^n$. We introduce a continuous syndrome projection matrix $H \in \mathbb{R}^{d \times n}$, where $d < n$. Concurrently, a syndrome generator $G$ defines a deterministic mapping from a watermark message $m \in \{0, 1\}^L$ to a continuous constraint vector $G(m) \in \mathbb{R}^d$, where $L$ is independent of $d$ and $G(\cdot)$ remains fixed throughout the entire pipeline.

The proactive protection process modulates the host image to generate a protected image that satisfies a linear algebraic constraint. Without loss of generality, and to maintain consistency with the subsequent watermarking-based ownership verification, we denote the watermarked image (the redundancy-injected version of $I_{ori}$) as $I_{wm} \in \mathbb{R}^n$, which satisfies:
\begin{equation}
\label{eq:constrain}
    H I_{wm} = G(m).
\end{equation}
Under adversarial manipulation in the continuous spatial domain, the attacked image is denoted as $I_{atk} = I_{wm} + e$. We explicitly decompose the composite error vector as $e = e_{tamper} + e_{noise}$, where $e_{tamper} \in \mathbb{R}^n$ represents the malicious image tampering and $e_{noise} \in \mathbb{R}^n$ denotes the global energy-bounded signal distortions (e.g., JPEG compression). 

\begin{figure}[!t]
    \centering
    \includegraphics[width=\textwidth]{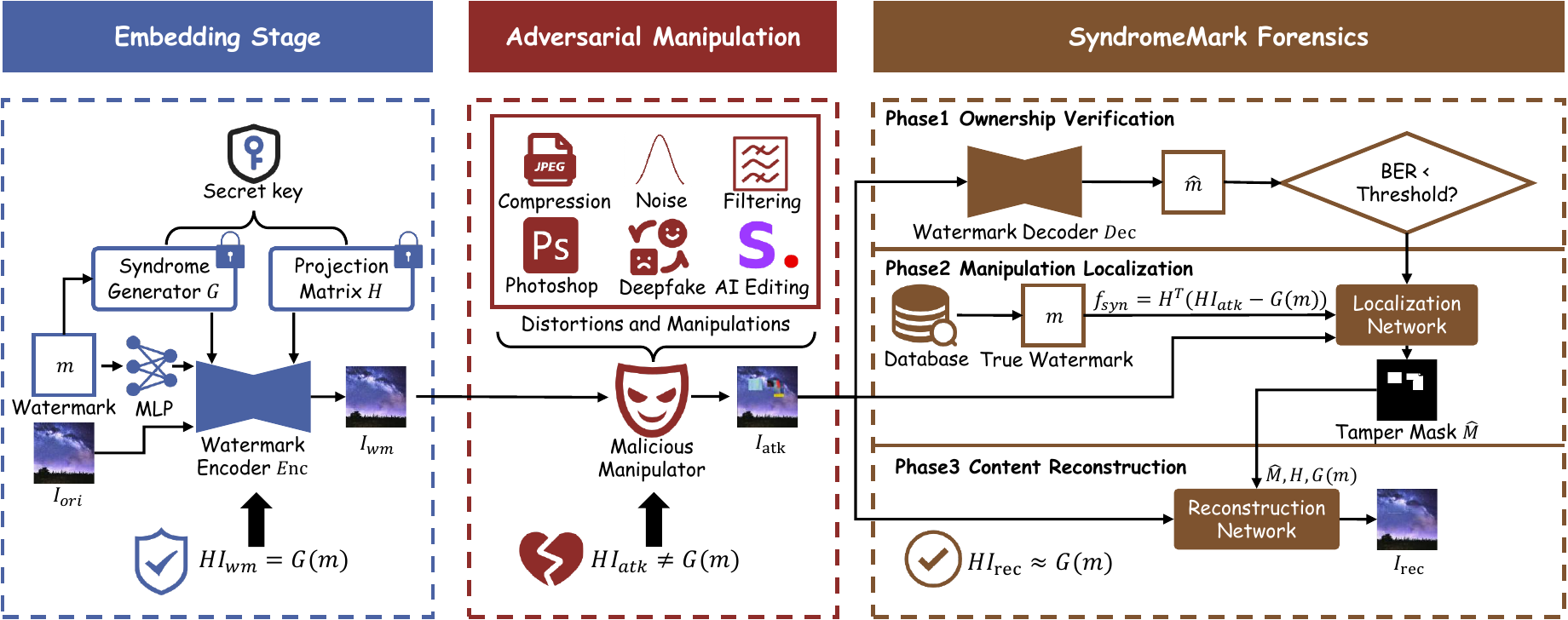}
    \caption{Workflow of SyndromeMark. The embedding stage binds the host image to a continuous algebraic invariant. Upon adversarial manipulation, the framework sequentially executes ownership verification, syndrome-driven localization, and syndrome-guided semantic reconstruction.}
    \label{fig:overall_architecture}
    \vspace{-4mm}
\end{figure}

As illustrated in Phase 1 of Figure~\ref{fig:overall_architecture}, the defender first extracts a predicted message $\hat{m}$ through a watermark decoder to verify ownership. Upon success, the error-free ground-truth $m$ is retrieved from a secure database to construct the reference target $G(m)$. This forensic protocol mitigates the risk of the avalanche effect, where minor bit errors in $\hat{m}$ would cause massive divergence in the target constraint $G(\hat{m})$.
By applying the secret projection matrix $H$ to the attacked image alongside the ground-truth $m$, the defender isolates the continuous syndrome residual $s \in \mathbb{R}^d$:
\begin{equation}
    \begin{aligned}
    s &= H I_{atk} - G(m) \\
    &= H(I_{wm} + e_{tamper} + e_{noise}) - G(m) \\
    &= H e_{tamper} + H e_{noise} \approx H e_{tamper},
\end{aligned}
\end{equation}

where the approximation holds due to the physical reality that malicious image manipulations inherently induce massive pixel-level variations, whereas external distortions $e_{noise}$ must remain strictly energy-bounded to preserve image fidelity. Furthermore, as will be shown in Section~\ref{sec:CSF}, we structurally design the matrix $H$ as a sparse block-diagonal semi-orthogonal projection, which mathematically guarantees that the absolute energy of any arbitrary signal cannot be amplified during projection. Consequently, the continuous syndrome residual $s$ serves as a robust prior in syndrome space to indicate the tampered regions.

Guided by the foundation, our continuous syndrome forensics framework is formulated to achieve four practical system goals:
\textbf{1) Invisibility:} The proactive embedding process must not noticeably reduce the visual quality of $I_{ori}$.
\textbf{2) Ownership Verification:} The system must robustly extract the message $m$ to claim ownership, even under malicious manipulation or distortion.
\textbf{3) Robust Localization:} The system must accurately determine the spatial mask corresponding to $e_{tamper}$ by utilizing algebraic syndrome residuals, mitigating false positives caused by global energy-bounded noise.
\textbf{4) Content Reconstruction:} The system must synthesize visually plausible original content within the manipulated regions such that the reconstructed image $I_{rec}$ aligns with the target algebraic invariant (i.e., $H I_{rec} \approx G(m)$).

\subsection{Threat Model}
\label{sec:threat_model}

\textbf{Threat Model.} We assume a powerful adversary who possesses full knowledge of the system architecture and training strategies. However, the attacker does not know the exact parameters (weights) of the projection matrix $H$ and the generator $G$, which act as the system's secret keys and are kept securely by the owner or the scrutinizer. Based on the knowledge of the system mechanisms, the attacker is capable of conducting sophisticated adaptive attacks, such as training proxy surrogate models to approximate the invariant mapping and crafting white-box adversarial perturbations on these surrogates. 

The attacker's goal is to modify the protected image $I_{wm}$ to create a forged image $I_{atk} = I_{wm} + e_{tamper} + e_{noise}$. Specifically, the attacker can perform two types of operations:

\textbf{Localized Tampering ($e_{tamper}$):} Editing specific regions (e.g., object removal, copy-move, and splicing) to alter the semantic integrity or visual facts.

\textbf{Global Distortion ($e_{noise}$):} Applying image post-processing operations (e.g., JPEG compression, Gaussian blur) to the whole image to obscure the tampering traces.

We exclude trivial Denial-of-Service (DoS) attacks that completely destroy the image (such as cropping 90\% of the image or painting it black). While these extreme attacks can easily erase the protection, they also ruin the image itself, making it unusable. Therefore, we assume the forged image still maintains sufficient visual quality to appear realistic.

\section{Purely Linear Solution: Continuous Syndrome Forensics (CSF)}
\label{sec:CSF}

\subsection{Architectural Design of CSF}
\label{subsec:csf_design}

With the established algebraic invariant $H I_{wm} = G(m)$, we introduce Continuous Syndrome Forensics (CSF). CSF represents the purely linear track of our forensic paradigm. It realizes the algebraic constraint satisfaction of classical error correction codes within the continuous spatial domain while circumventing the limitations of traditional compressive sensing \citep{donoho2006compressed} to attain mathematical elegance, providing an algebraic basis for the spatial prior used in our framework. To translate this formulation into a practical defense, the construction of the projection matrix $H$ and the embedding process must address three core design challenges:

\textbf{Joint Optimization.} Directly forcing a natural image into a strict algebraic subspace defined by a predefined, randomly initialized matrix $H$ presents a formidable challenge, typically causing unacceptable visual artifacts. To balance algebraic integrity with visual fidelity, we propose a joint optimization strategy where the watermark encoder, the watermark projector (a multi-layer perceptron (MLP)), the watermark decoder, and the projection matrix $H$ are trainable. The binary watermark message $m$ is first projected into a spatial feature map via the projector. This feature map is concatenated with the original image $I_{ori}$ and fed into a deep encoding network ($Enc$) to generate the watermarked image: $I_{wm} = Enc(I_{ori} \oplus MLP(m))$, where $\oplus$ denotes channel-wise concatenation. To fulfill the ownership verification goal, the watermarked image passes through a differentiable distortion layer (applying random noise, blurring, etc.) before reaching the decoder network ($Dec$). The decoder extracts the predicted message $\hat{m} = Dec(Distortion(I_{wm}))$. The embedding stage is optimized using a joint loss function:
\begin{equation}
\begin{aligned}
\label{eq:phase1_loss}
\mathcal{L}_{embed} = \;& \lambda_{fid} \mathcal{L}_{fid}(I_{wm}, I_{ori}) + \lambda_{wm} \mathcal{L}_{wm}(\hat{m}, m) + \lambda_{syn} \| H I_{wm} - G(m) \|_2^2,
\end{aligned}
\end{equation}
where $\lambda_{fid}$, $\lambda_{wm}$, and $\lambda_{syn}$ are corresponding weighting parameters. To make the computational objectives clear, fidelity loss $\mathcal{L}_{fid}$ combines mean squared error (MSE) and LPIPS perceptual loss \citep{zhang2018unreasonable} to encourage visual fidelity; $\mathcal{L}_{wm}$ utilizes binary cross-entropy (BCE) to guarantee robust watermark extraction under distortions; and the syndrome loss directly minimizes the MSE between the projection $H I_{wm}$ and the target $G(m)$ to enforce the continuous algebraic constraint. Once fully trained, the parameters of the optimized semi-orthogonal matrix $H$ and the frozen generator $G$ are securely stored. They are held fixed during subsequent forensic training and inference in both CSF and SyndromeMark.

\textbf{Spatial Back-Projection via Semi-Orthogonality.} When the protected image is attacked, the computed residual $s \approx H e_{tamper}$ resides in the lower-dimensional syndrome space $\mathbb{R}^d$. However, our forensic objective is to achieve manipulation localization in the original spatial pixel space $\mathbb{R}^n$. To bridge this dimensional gap, we enforce a semi-orthogonal parameterization constraint on the projection matrix during training, satisfying $H H^\top = I_d$, where $I_d$ is the identity matrix. Rather than relying on soft penalty losses that yield approximation errors, we apply hard orthogonal parameterization to the network weights, operationally implemented via \texttt{torch.nn.utils.parametrizations.orthogonal} in PyTorch. Consequently, the transpose $H^\top$ intrinsically acts as the Moore-Penrose pseudo-inverse of $H$, allowing the defender to compute a back-projected spatial error map $f_{syn} \in \mathbb{R}^n$:
\begin{equation}
    \label{eq:f_syn}
    f_{syn} = H^\top s \approx H^\top H e_{tamper}.
\end{equation}
The operator $H^\top H$ functions as an orthogonal projector onto the row space of $H$, yielding the minimum-norm spatial representation of the manipulation errors.

\begin{figure}[!t]
    \centering
    \begin{subfigure}{0.49\textwidth}
        \centering
        \includegraphics[width=\linewidth]{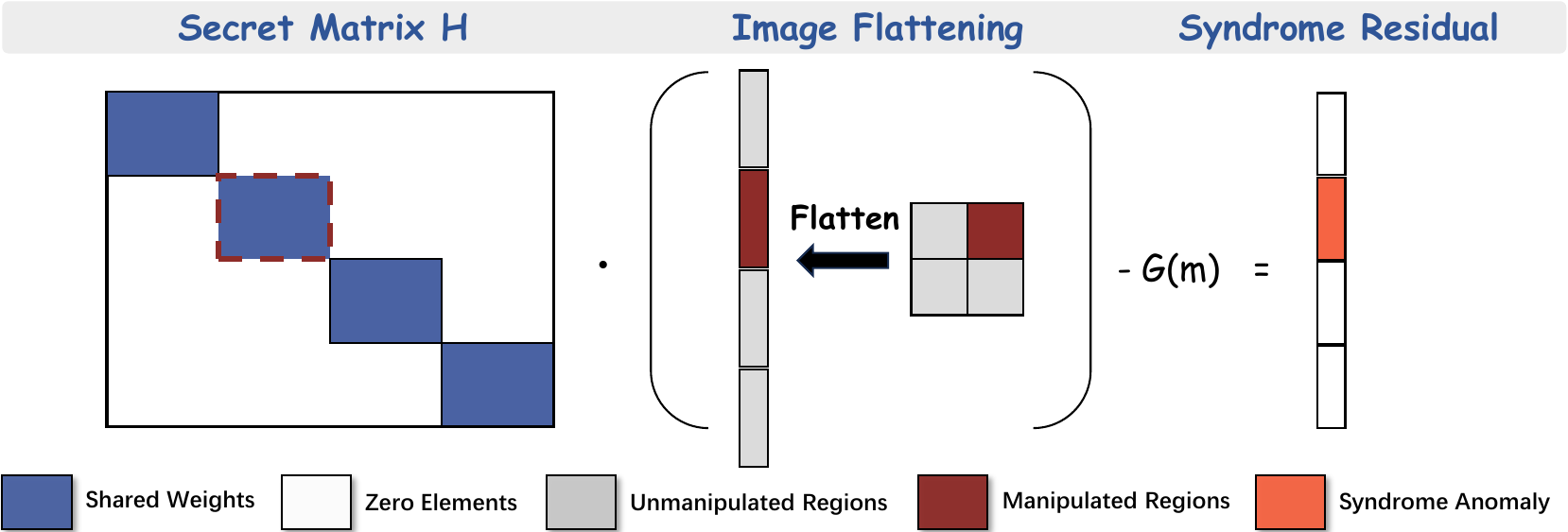} 
        \caption{Syndrome Residual Calculation for CSF}
        \label{fig:csf_architecture}
    \end{subfigure}
    \hfill
    \begin{subfigure}{0.49\textwidth}
        \centering
        \includegraphics[width=\linewidth]{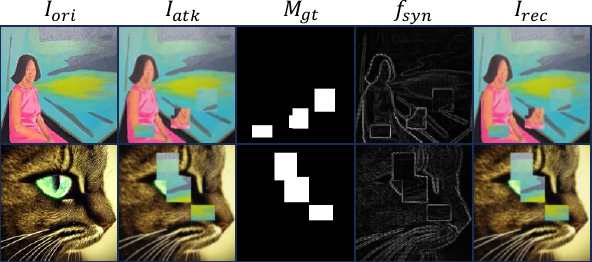}
        \caption{Algebraic Curses of CSF}
        \label{fig:csf_limitations}
    \end{subfigure}
    
    \caption{Visualization for theoretical foundation and algebraic curses of CSF: (a) The sparse block-diagonal semi-orthogonal matrix $H$ isolates localized tampering in syndrome residual. (b) High-frequency host textures leak into the spatial syndrome domain (Curse 1), and pure mathematical optimization fails to reconstruct semantic content in underdetermined regions (Curse 2).}
    \label{fig:csf_overview}
\end{figure}

\textbf{Block-Diagonal Topology for Local Energy Detection.} Traditional compressive sensing employs dense global projection matrices and relies on strict global sparsity assumptions to solve for exact pixel-level manipulation. When practical large-area manipulations occur, this global sparsity is violated, causing localized tampering errors to smear across the entire back-projected spatial map. To avoid these issues, CSF adopts a sparse block-diagonal topology. Given the global image dimension $n$ and global syndrome dimension $d$, we partition the host image into $B$ non-overlapping blocks, where each local block has a dimension of $n_b = n/B$. We employ a shared local linear projection matrix $H_{sub} \in \mathbb{R}^{d_b \times n_b}$ to map each block into a local syndrome of dimension $d_b = d/B$. From a global perspective, the complete projection matrix $H \in \mathbb{R}^{d \times n}$ is constructed as $H = \text{diag}(H_{sub}, H_{sub}, \dots, H_{sub})$, as visualized in Figure~\ref{fig:csf_architecture}. Operationally implemented as a non-overlapping convolutional layer, this topological structure ensures that computations for different spatial regions remain independent. 

Crucially, this design fundamentally shifts the forensic paradigm. Rather than struggling with intractable equations for exact pixel-level localization, CSF leverages this topology for \textit{local residual energy detection}. Because the blocks are isolated, an intact block yields a local syndrome residual with near-zero energy, containing only bounded noise. Conversely, tampering can produce a detectable local syndrome response when its projected contribution is sufficiently large relative to embedding mismatch and external distortions. This block-wise energy mapping not only prevents spatial error smearing but also explains why CSF remains highly effective even under massive, non-sparse tampering.

\textbf{Formal Theoretical Analysis.} Appendix~\ref{appx:thm} formalizes four properties of the linear formulation: the absence of cross-block propagation in the projection operator (Proposition~\ref{prop:isolation}), a sufficient condition for sparse-error uniqueness and a condition for a nonzero block response (Theorem~\ref{thm:resolution}), noise non-amplification and an angle-dependent residual bound (Theorem~\ref{thm:energy_bound}), and the rank condition for unique reconstruction with known unmodified elements under exact constraints (Theorem~\ref{thm:rank}). These results characterize the idealized linear model and do not by themselves establish the localization or reconstruction performance of the learned system discussed in Section~\ref{sec:syndromemark}.


\subsection{The Algebraic Curses: Bridging Theory and Reality}
\label{subsec:algebraic_curses}

While the idealized CSF model provides useful algebraic properties, applying it to natural images introduces two primary algebraic curses, directly motivating our network-augmented SyndromeMark introduced in the next section.

\textbf{Curse 1: Internal Self-Interference in Localization.} 
In practice, due to the strict visual fidelity requirements, the initial embedding constraint $H I_{wm} = G(m)$ is relaxed into an approximation. This internal residual mismatch contains high-frequency host textures that are leaked into the syndrome domain. Consequently, the $f_{syn}$ map suffers from internal self-interference, making the pure linear filters struggle to effectively distinguish host textures from true tampering (evidenced by the structural host outlines visible in the fourth column of Figure~\ref{fig:csf_limitations}). This physical reality necessitates a non-linear discriminator capable of learning structural differences.

\textbf{Curse 2: Underdetermined Ambiguity in Reconstruction.} 
Algebraic reconstruction requires the number of tampered pixels within a block to not exceed the local syndrome dimension $d_b$. Large-area manipulations easily violate this condition, rendering the local linear system severely underdetermined. Since the resulting infinite null space lacks semantic constraints, purely mathematical solvers (e.g., FISTA \citep{beck2009fast}) converge to meaningless high-frequency noise rather than visually plausible content (see the $I_{rec}$ column in Figure~\ref{fig:csf_limitations}, which fails to reconstruct).

\section{Network-Augmented CSF: SyndromeMark}
\label{sec:syndromemark}

To resolve the physical curses of CSF, SyndromeMark integrates the algebraic foundation with the empirical semantic capacity of deep neural networks. Rather than operating as a purely data-driven black box that blindly detects visual inconsistencies, SyndromeMark utilizes neural networks as intelligent semantic solvers explicitly guided by the continuous algebraic constraints.

\subsection{Syndrome-Driven Localization}
\label{subsec:lnet}

As illustrated in Figure~\ref{fig:overall_architecture}, to resolve Curse 1, SyndromeMark employs a Localization Network (LNet) to predict the manipulation mask $\hat{M}$. As discussed in Section~\ref{sec:problem_formulation} and Theorem~\ref{thm:energy_bound} in the Appendix~\ref{proof:thm2}, the semi-orthogonal projection prevents noise amplification. Under the assumed magnitude gap between tampering and external distortions, the projected tampering response dominates
the projected noise provided that the tampering retains a sufficiently large component in the projection row space. Since the back-projected syndrome $f_{syn}$ inherently isolates this tampering signal, LNet does not need to learn robust features from scratch. Instead, its sole focus is to resolve the remaining internal interference: distinguishing true tampering from host texture leakage.

To achieve this, LNet leverages the algebraically-anchored prior by concatenating the attacked RGB image with the magnitude and energy of the residual:
\begin{equation}
    Input = I_{atk} \oplus |f_{syn}| \oplus |f_{syn}|^2.
\end{equation}
The squared term $|f_{syn}|^2$ highlights severe semantic manipulations while suppressing the low-energy texture leakage. Guided by this augmented input, LNet functions as a spatial discriminator that effectively distinguishes true tampering from the internal self-interference of the host image. 

To address the class imbalance typical of sparse manipulations, LNet is supervised by a combined loss:
\begin{equation}
    \label{eq:phase2}
    \mathcal{L}_{phase2} = \lambda_{dice} \mathcal{L}_{dice}(\hat{M}, M_{gt}) + \lambda_{focal} \mathcal{L}_{focal}(\hat{M}, M_{gt}),
\end{equation}
where $M_{gt}$ is the ground-truth mask. $\mathcal{L}_{dice}(\cdot)$ and  $\mathcal{L}_{focal}(\cdot)$ denote the commonly used dice loss \citep{milletari2016v} and focal loss \citep{lin2017focal}, weighted by the trade-off hyper-parameters $\lambda_{dice}$ and $\lambda_{focal}$, respectively.

\subsection{Syndrome-Guided Semantic Reconstruction}
\label{subsec:reconstruction}

To resolve the underdetermined ambiguity of Curse 2, SyndromeMark employs a Reconstruction Network (RNet). While pure algebraic solvers yield meaningless numerical noise within this space, RNet navigates the ambiguity by leveraging data-driven visual priors learned from natural images for semantic inpainting. To preserve the unmanipulated authentic background, the reconstructed image $I_{rec}$ is formulated as a conditional composite mapping:
\begin{equation}
    I_{rec} = I_{atk} \odot (1 - \hat{M}) + \text{RNet}\Big(I_{atk} \odot (1 - \hat{M}) \oplus \hat{M}\Big) \odot \hat{M},
\end{equation}
where $\oplus$ denotes channel-wise concatenation and $\odot$ represents Hadamard product. This design restricts network modifications entirely within the tampered regions bounded by $\hat{M}$ (which is predicted by LNet using $f_{syn}$, thereby providing syndrome-anchored spatial conditioning to RNet).

To ensure the synthesized content is visually plausible and algebraically verifiable, RNet is optimized via a dual-objective loss:
\begin{equation}
    \label{eq:phase3}
    \mathcal{L}_{rec} = \lambda_{vis} \mathcal{L}_{vis}(I_{rec}, I_{wm}) + \lambda_{syn} \| H I_{rec} - G(m) \|_2^2.
\end{equation}
Here, $\mathcal{L}_{vis}$ combines mean squared error and LPIPS to maintain fidelity, while the syndrome term acts as an implicit algebraic regularization. By penalizing deviations from the continuous invariant during training, RNet learns to generate semantic content that naturally aligns with the valid algebraic subspace and reduces output constraint errors $\| H I_{rec} - G(m) \|_2^2$, bypassing the limitations of pure linear solvers discussed in Curse 2.




\section{Experimental Evaluation}
\label{sec:experiments}

We evaluate our proposed methods against state-of-the-art forensic methods to validate the synergy between the continuous algebraic foundation and neural networks. Due to space constraints, the main text focuses on the core capabilities: manipulation localization, semantic reconstruction under global distortions, and the necessity of the algebraic prior. Comprehensive implementation details and complete evaluations are provided in Appendix~\ref{appx:implementation} and~\ref{appx:extended_results}.

\begin{figure*}[!t]
    \centering
    \includegraphics[width=\textwidth]{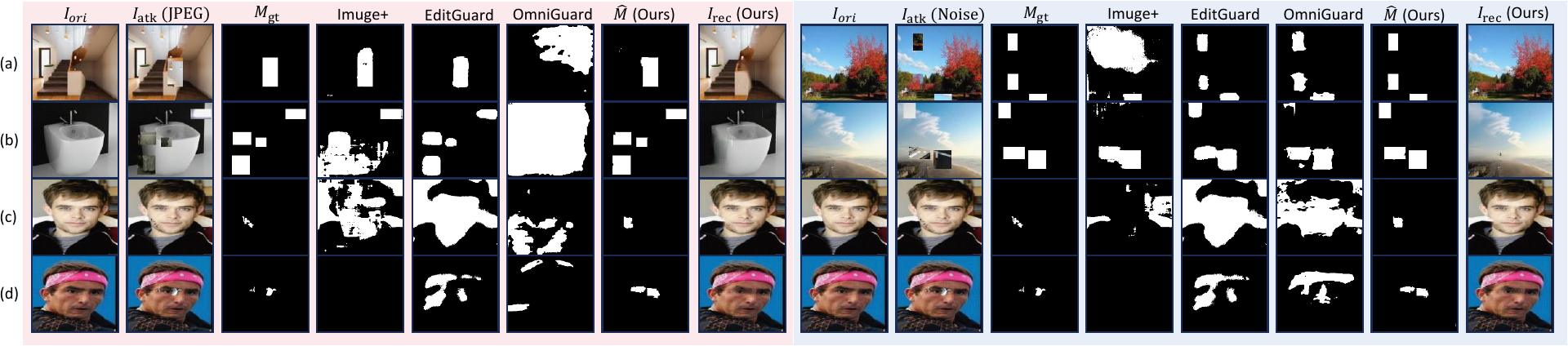}
    \caption{Visual comparison of robustness against JPEG compression (left, red) and Gaussian noise (right, blue) across various manipulations where (a) splicing and (b) copy-move attacks on the PASCAL VOC dataset \citep{Dataset:PASCAL}, and semantic edits including (c) adding scars and (d) adding glasses on the CelebA dataset \citep{Dataset:CelebA}. }
    \label{fig:qualitative_comparison}

\end{figure*}

\subsection{Experimental Setup}

\begin{wrapfigure}{r}{0.45\textwidth}
\vspace{-3mm}
\centering
\includegraphics[width=\linewidth]{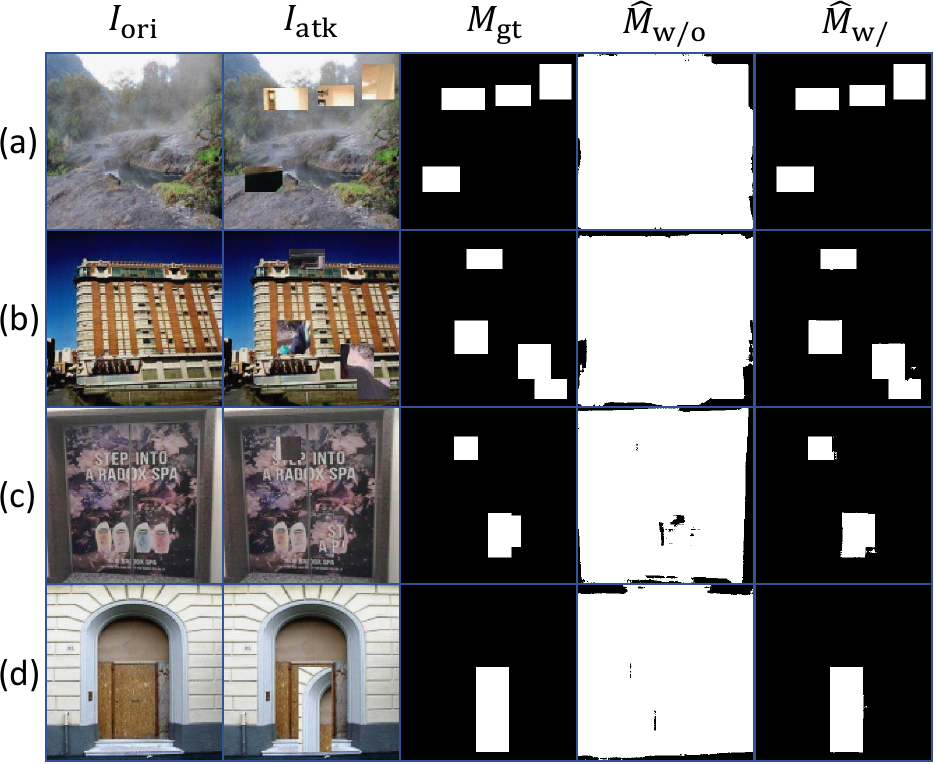}
\caption{Localization ablation with vs. without the syndrome prior under (a) Splicing + Noise, (b) Splicing + JPEG, (c) Copy-move + Noise, and (d) Copy-move + JPEG.}
\label{fig:ablation_without_fsyn}
\vspace{-3mm}
\end{wrapfigure}

\textbf{Datasets.} To ensure the learned invariants are domain-agnostic rather than overfitted to specific sensor noises or low-level textures inherent in natural datasets, the entire framework is trained on $5,000$ images randomly generated via Stable Diffusion \citep{rombach2022high_stable_diffusion}. We demonstrate generalization through zero-shot testing on unseen natural datasets, specifically PASCAL VOC \citep{Dataset:PASCAL} for general manipulations and CelebA \citep{Dataset:CelebA} for facial deepfakes, without any fine-tuning.

\textbf{Baselines and Metrics.} We benchmark against passive forensics (MVSS-Net \citep{PassiveMVSSNet}, HiFiNet \citep{PassiveHiFiNet}, RelayFormer \citep{PassiveRelayformer}) and proactive defenses (EditGuard \citep{BaselineEditGuard}, OmniGuard \citep{BaselineOmniGuard}, Imuge+ \citep{ProactiveImmunePlus}, RecoverMark \citep{ProactiveRecoverMark}). Localization performance is evaluated using pixel-level F1-Score and Area Under the Curve (AUC). Semantic reconstruction fidelity is measured by Peak Signal-to-Noise Ratio (PSNR) in dB and Learned Perceptual Image Patch Similarity (LPIPS) \citep{zhang2018unreasonable}.

\begin{table*}[!t]
\centering
\caption{Quantitative comparison on the CelebA \citep{Dataset:CelebA} under deepfake manipulation.}
\label{tab:celebA_deepfake}

\resizebox{\textwidth}{!}{%
    \begin{tabular}{
        @{} c|c|
        c c | 
        c c | 
        c c | 
        c c | 
        c c      
        @{}
    }
        \toprule
        \toprule
        \multicolumn{2}{c|}{\multirow{3}{*}{\textbf{Method}}} & \multicolumn{10}{c}{\textbf{Localization}}  \\
        \cmidrule(l){3-12}
        \multicolumn{2}{c|}{} & \multicolumn{2}{c|}{\textbf{Patch Remove}} & \multicolumn{2}{c|}{\textbf{Gaussian Blur}} & \multicolumn{2}{c|}{\textbf{Gaussian Noise}} & \multicolumn{2}{c|}{\textbf{JPEG}} & \multicolumn{2}{c}{\textbf{No Distortion}} \\
        \cmidrule(l){3-12}
        \multicolumn{2}{c|}{} & {\textbf{F1} $\uparrow$} & {\textbf{AUC} $\uparrow$} & {\textbf{F1} $\uparrow$} & {\textbf{AUC} $\uparrow$} & {\textbf{F1} $\uparrow$} & {\textbf{AUC} $\uparrow$} & {\textbf{F1} $\uparrow$} & {\textbf{AUC} $\uparrow$} & {\textbf{F1} $\uparrow$} & {\textbf{AUC} $\uparrow$} \\
        \midrule
        \multirow{4}{*}{\rotatebox{90}{\textbf{Passive}}}
        & MVSS-Net \citep{PassiveMVSSNet}   
        & \databarRatio[softred]{0.2085} & \databarRatio[softblue]{0.8948} 
        & \databarRatio[softred]{0.1618} & \databarRatio[softblue]{0.8936} 
        & \databarRatio[softred]{0.1453} & \databarRatio[softblue]{0.8020} 
        & \databarRatio[softred]{0.1357}  & \databarRatio[softblue]{0.8651} 
        & \databarRatio[softred]{0.5101}  & \databarRatio[softblue]{0.9770} \\
        \cmidrule{2-12}
        & HiFiNet \citep{PassiveHiFiNet}   
        & \databarRatio[softred]{0.0636} & \databarRatio[softblue]{0.8545} 
        & \databarRatio[softred]{0.0384} & \databarRatio[softblue]{0.8575} 
        & \databarRatio[softred]{0.0447} & \databarRatio[softblue]{0.7676} 
        & \databarRatio[softred]{0.0186}  & \databarRatio[softblue]{0.6881} 
        & \databarRatio[softred]{0.1601}  & \databarRatio[softblue]{0.9572} \\
        \cmidrule{2-12}
        & RelayFormer \citep{PassiveRelayformer}   
        & \databarRatio[softred]{0.3001} & \databarRatio[softblue]{0.9714} 
        & \databarRatio[softred]{0.3221} & \databarRatio[softblue]{0.9637} 
        & \databarRatio[softred]{0.2676} & \databarRatio[softblue]{0.9612} 
        & \databarRatio[softred]{0.2828}  & \databarRatio[softblue]{0.9563} 
        & \databarRatio[softred]{0.4049}  & \databarRatio[softblue]{0.9733} \\
        \midrule
        \multirow{6}{*}{\rotatebox{90}{\textbf{Proactive}}}
        & Imuge+ \citep{ProactiveImmunePlus}     
        & \databarRatio[softred]{0.0260} & \databarRatio[softblue]{0.6567} 
        & \databarRatio[softred]{0.0481} & \databarRatio[softblue]{0.8523} 
        & \databarRatio[softred]{0.0088} & \databarRatio[softblue]{0.3843} 
        & \databarRatio[softred]{0.0339}  & \databarRatio[softblue]{0.7993} 
        & \databarRatio[softred]{0.0469}  & \databarRatio[softblue]{0.8084} \\
        \cmidrule{2-12}
        & EditGuard \citep{BaselineEditGuard} 
        & \databarRatio[softred]{0.0426} & \databarRatio[softblue]{0.7895} 
        & \databarRatio[softred]{0.0158} & \databarRatio[softblue]{0.5792} 
        & \databarRatio[softred]{0.1680} & \databarRatio[softblue]{0.8671} 
        & \databarRatio[softred]{0.1078}  & \databarRatio[softblue]{0.8746} 
        & \databarRatio[softred]{0.0967}  & \databarRatio[softblue]{0.9520} \\
        \cmidrule{2-12}
        & OmniGuard \citep{BaselineOmniGuard} 
        & \databarRatio[softred]{0.4099} & \databarRatio[softblue]{0.9807} 
        & \databarRatio[softred]{0.0508} & \databarRatio[softblue]{0.8252} 
        & \databarRatio[softred]{0.0174} & \databarRatio[softblue]{0.5619} 
        & \databarRatio[softred]{0.0243}  & \databarRatio[softblue]{0.6329} 
        & \databarRatio[softred]{0.5486}  & \databarRatio[softblue]{0.9978} \\
        \cmidrule{2-12}
        & RecoverMark~\citep{ProactiveRecoverMark} 
        & \databarRatio[softred]{0.5489} & \databarRatio[softblue]{0.9641} 
        & \databarRatio[softred]{0.5177} & \databarRatio[softblue]{0.9685} 
        & \databarRatio[softred]{0.7519} & \databarRatio[softblue]{0.9942} 
        & \databarRatio[softred]{0.7870}  & \databarRatio[softblue]{0.9933} 
        & \databarRatio[softred]{0.9746}  & \databarRatio[softblue]{0.9963} \\
        \cmidrule{2-12}
        & SyndromeMark (Ours) 
        & \databarRatio[softred]{0.5538} & \databarRatio[softblue]{0.9644} 
        & \databarRatio[softred]{0.5220} & \databarRatio[softblue]{0.9899} 
        & \databarRatio[softred]{0.4377} & \databarRatio[softblue]{0.9028} 
        & \databarRatio[softred]{0.4350}  & \databarRatio[softblue]{0.9901} 
        & \databarRatio[softred]{0.5057}  & \databarRatio[softblue]{0.9874} \\
        \midrule[1.5pt]
        \multicolumn{2}{c|}{\multirow{3}{*}{\textbf{Method}}} & \multicolumn{10}{c}{\textbf{Reconstruction}} \\
        \cmidrule(l){3-12}
        \multicolumn{2}{c|}{} & \multicolumn{2}{c|}{\textbf{Patch Remove}} & \multicolumn{2}{c|}{\textbf{Gaussian Blur}} & \multicolumn{2}{c|}{\textbf{Gaussian Noise}} & \multicolumn{2}{c|}{\textbf{JPEG}} & \multicolumn{2}{c}{\textbf{No Distortion}} \\
        \cmidrule(l){3-12}
        \multicolumn{2}{c|}{} & \textbf{PSNR} $\uparrow$ & \textbf{LPIPS} $\downarrow$ & \textbf{PSNR} $\uparrow$ & \textbf{LPIPS} $\downarrow$ & \textbf{PSNR} $\uparrow$ & \textbf{LPIPS} $\downarrow$ & \textbf{PSNR} $\uparrow$ & \textbf{LPIPS} $\downarrow$ & \textbf{PSNR} $\uparrow$ & \textbf{LPIPS} $\downarrow$ \\
        \midrule
        \multicolumn{2}{c|}{Imuge+ \citep{ProactiveImmunePlus} }
        & \databarPSNR[softred]{14.04} & \databarRatio[softblue]{0.0140}
        & \databarPSNR[softred]{12.11} & \databarRatio[softblue]{0.0150}
        & \databarPSNR[softred]{10.22} & \databarRatio[softblue]{0.0191}
        & \databarPSNR[softred]{10.87} & \databarRatio[softblue]{0.0164}
        & \databarPSNR[softred]{10.95} & \databarRatio[softblue]{0.0177} \\
        \cmidrule{1-12}
        \multicolumn{2}{c|}{RecoverMark~\citep{ProactiveRecoverMark}}
        & \databarPSNR[softred]{18.86} & \databarRatio[softblue]{0.1448}
        & \databarPSNR[softred]{22.48} & \databarRatio[softblue]{0.1428}
        & \databarPSNR[softred]{22.86} & \databarRatio[softblue]{0.1413}
        & \databarPSNR[softred]{22.38} & \databarRatio[softblue]{0.1417}
        & \databarPSNR[softred]{29.10} & \databarRatio[softblue]{0.0169} \\
        \cmidrule{1-12}
        \multicolumn{2}{c|}{SyndromeMark (Ours)}
        & \databarPSNR[softred]{23.76} & \databarRatio[softblue]{0.1479}
        & \databarPSNR[softred]{24.78} & \databarRatio[softblue]{0.1923}
        & \databarPSNR[softred]{25.67} & \databarRatio[softblue]{0.1483}
        & \databarPSNR[softred]{29.58} & \databarRatio[softblue]{0.0536}
        & \databarPSNR[softred]{32.85} & \databarRatio[softblue]{0.0252} \\
        \bottomrule
        \bottomrule
    \end{tabular}%
}
    \vspace{-1mm}
\end{table*}

\subsection{Main Results: Localization and Semantic Reconstruction}
\label{subsec:main_results}

We evaluate SyndromeMark against state-of-the-art baselines. As illustrated in Figure~\ref{fig:qualitative_comparison}, existing proactive defenses typically rely on fragile empirical embeddings that degrade globally under post-processing. These baselines misinterpret the global distortions as massive tampering, yielding highly inaccurate masks. Guided by the algebraically-anchored prior, SyndromeMark successfully maintains precise tamper boundaries and reconstructs visually coherent content.

Quantitatively, Table~\ref{tab:celebA_deepfake} presents evaluations on CelebA \citep{Dataset:CelebA} against Deepfakes (extended results on PASCAL VOC \citep{Dataset:PASCAL} are provided in Appendix~\ref{appx:extended_results}). Under global distortions, SyndromeMark reports moderate F1-scores ($\sim0.43-0.55$) but exceptionally high AUC scores. Empirical analysis across all deepfake cases reveals that this disparity stems from two factors: first, $34.4\%$ of misclassified pixels lie within a $2$-pixel band around the soft-blended edit contours; second, localized facial attribute edits occupy only $0.798\%$ of image pixels on average ($\sim 523$ pixels, where the background is $124\times$ larger), so even a low pooled background pixel FPR of $1.17\%$ disproportionately lowers precision. The high AUC confirms that our syndrome prior consistently preserves the accurate probabilistic ranking of tampered versus untampered pixels. While RecoverMark achieves higher localization F1 on CelebA under noise, JPEG, and clean conditions (whereas SyndromeMark leads under patch removal and blur, and outperforms general proactive baselines on PASCAL VOC), it fundamentally relies on the restrictive assumption of embedding facial features into an unmanipulated surrounding 
background, which prevents its application to unconstrained natural scenes. Similarly, passive RelayFormer attains higher F1 on natural splicing but lacks ownership verification and content reconstruction. Regarding reconstruction, SyndromeMark consistently outperforms frameworks like RecoverMark in pixel fidelity PSNR (e.g., $29.58$ dB vs. $22.38$ dB under JPEG compression) while maintaining competitive, non-dominant perceptual LPIPS due to the classical perception-distortion trade-off, which indicates the neural network can successfully reconstruct visually plausible semantic content guided by the continuous algebraic constraints.


\subsection{Ablation Study: The Synergy of Algebra and Neural Networks}
\label{subsec:ablation}

To validate the architectural design, we conduct input-modality ablation studies on the Localization Network (LNet) to isolate how the algebraically-anchored prior mitigates reality gaps.

\textbf{Necessity of the Syndrome Prior.}  We compare the LNet incorporating the syndrome prior ($\hat{M}_{w/}$) against a baseline trained without the prior ($\hat{M}_{w/o}$). As illustrated in Figure~\ref{fig:ablation_without_fsyn}, the RGB-only baseline fails catastrophically under external distortions. Relying purely on empirical artifacts, it cannot differentiate localized manipulations from global post-processing, yielding massive false positives. In contrast, incorporating $f_{syn}$ precisely isolates tampered regions, confirming that the syndrome prior is indispensable for robust localization.

\begin{wrapfigure}{l}{0.35\textwidth}
\vspace{-3mm}
\centering
\includegraphics[width=\linewidth]{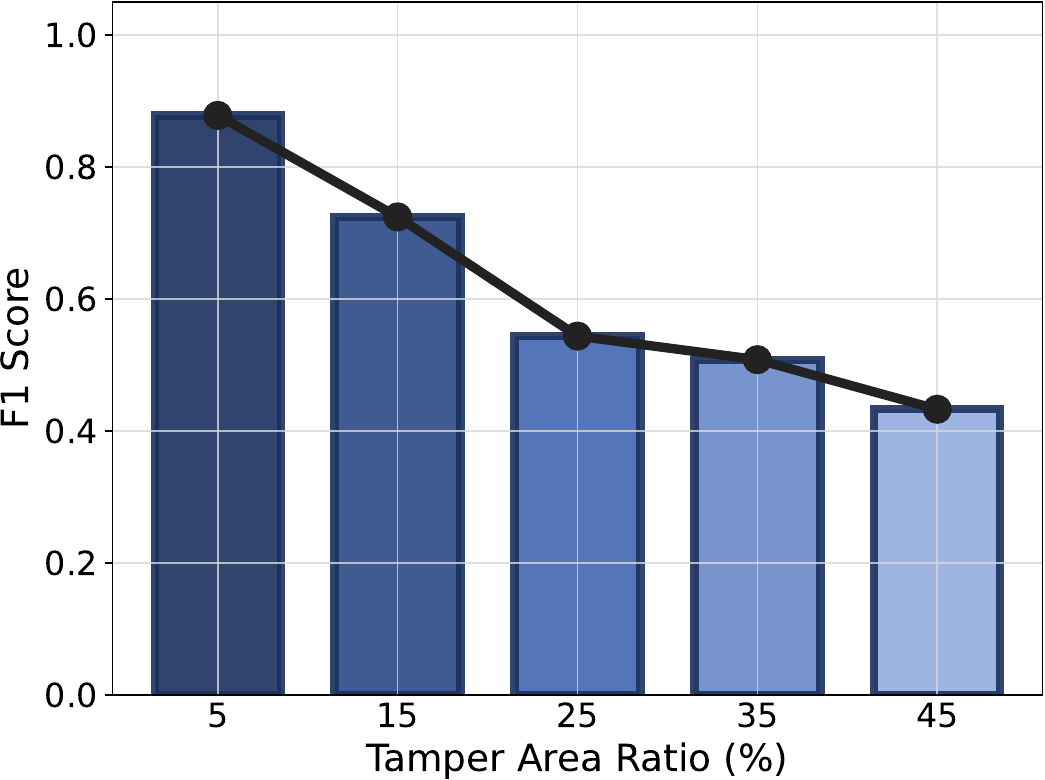}
\caption{Ablation Study of Phase 2 Localization under Syndrome-Only Input.}
\label{fig:ablation_fsyn_only}
\vspace{-6mm}
\end{wrapfigure}

\textbf{Necessity of the Host Image.} Conversely, feeding LNet only the syndrome prior ($f_{syn}$) without RGB context ($I_{atk}$) yields strong F1-scores ($\sim 0.85$) at lower tamper ratios (see Figure~\ref{fig:ablation_fsyn_only}). However, as the tamper area increases to $45\%$, performance degrades significantly (F1 drops to $\sim 0.43$). This aligns with Curse 1: large manipulations trigger severe internal self-interference, causing host textures to leak into the syndrome map. Without the RGB input to provide semantic and spatial context, LNet struggles to distinguish true tampering from texture leakage. Thus, robust localization fundamentally requires fusing the algebraic prior with the semantic context of the host image.

\textbf{Controlled Ablation on Auxiliary Input Modalities and Clean False Positives.} To verify that the utility of $f_{syn}$ stems from the learned algebraic invariant rather than generic high-pass filtering, we evaluate LNet under identical backbones and training budgets across four inputs: RGB-only, High-pass residual ($|I_{atk} - \text{GaussianBlur}(I_{atk})|$), untrained random projection ($H_{rand}^\top H_{rand} I_{atk}$), and our Syndrome Prior. As shown in Table~\ref{tab:ablation_auxiliary_inputs}, untrained $H_{rand}$ barely improves over RGB-only ($0.4939$ vs.\ $0.4884$ AP) due to host interference, while high-pass filtering misinterprets JPEG block boundaries as tampering. Conversely, our syndrome prior achieves the highest AP ($0.5478$) while suppressing false positive rates on distortion-only images to $2.67\%$ on PASCAL VOC (JPEG) and $0.00\%$ on CelebA (see Figure~\ref{fig:qualitative_false_positive} for more details).

\begin{table}[!t]
\centering
\caption{Ablation on LNet auxiliary inputs, reporting localization average precision (AP) on CelebA dataset~\citep{Dataset:CelebA} and image-level false positive rate (FPR) on distorted images without manipulation (JPEG / Noise / 5-Condition Mean).}
\label{tab:ablation_auxiliary_inputs}
\renewcommand{\arraystretch}{1.15}
\setlength{\tabcolsep}{8pt}
\resizebox{\textwidth}{!}{%
{
\begin{tabular}{@{} l | c | c c c @{}}
\toprule
\toprule
\multirow{2}{*}{\textbf{Auxiliary Input Modality}} & \multirow{2}{*}{\textbf{CelebA AP} $\uparrow$} & \multicolumn{3}{c}{\textbf{Distorted Image without Manipulation FPR (JPEG / Noise / Mean)} $\downarrow$} \\
\cmidrule(l){3-5}
& & \textbf{PASCAL VOC} & \textbf{Stable Diffusion} & \textbf{CelebA} \\
\midrule
RGB-only (No Prior) & 0.4884 & 9.67\% / 2.83\% (3.13\%) & 5.00\% / 3.00\% (3.00\%) & 1.30\% / 1.30\% (0.78\%) \\
High-pass Spatial Residual & 0.5161 & 3.33\% / 1.00\% (1.17\%) & 5.00\% / 1.00\% (2.60\%) & 1.30\% / 0.00\% (0.26\%) \\
Random Projection ($H_{rand}$) & 0.4939 & 7.17\% / 2.17\% (2.60\%) & 3.00\% / 1.00\% (2.40\%) & 1.30\% / 1.30\% (1.30\%) \\
\textbf{Syndrome Prior (Ours)} & \textbf{0.5478} & \textbf{2.67\% / 0.17\% (0.93\%)} & \textbf{3.00\% / 1.00\% (2.00\%)} & \textbf{0.00\% / 0.00\% (0.00\%)} \\
\bottomrule
\bottomrule
\end{tabular}%
}
}
\end{table}

\textbf{Validation of Algebraic Regularization in Content Reconstruction.} To verify whether the syndrome consistency loss in Equation~8 enforces algebraic verifiability beyond standard inpainting, we compare our full RNet ($\lambda_{syn}=10000$) against an identical baseline trained with visual loss alone under identical inputs and predicted masks $\hat{M}$. As shown in Table~\ref{tab:ablation_rnet_constraint}, enforcing the syndrome loss reduces the normalized output constraint error $\text{MSE}_{syn} = \|HI_{rec}-G(m)\|_2^2$ by $32.01\%$ on PASCAL VOC and $19.85\%$ on Stable Diffusion while keeping visual PSNR within $0.15$ dB, confirming that it effectively guides synthesized completions to align with the valid algebraic subspace.

\begin{table}[!t]
\centering
\caption{Ablation on RNet training objective (Equation~8), reporting normalized output constraint error $\text{MSE}_{syn} = \|HI_{rec}-G(m)\|_2^2$ across evaluation datasets.}
\label{tab:ablation_rnet_constraint}
\renewcommand{\arraystretch}{1.15}
\setlength{\tabcolsep}{10pt}
\resizebox{\textwidth}{!}{%
{
\begin{tabular}{@{} c | c | c | c @{}}
\toprule
\toprule
\textbf{Reconstruction Training Objective (Equation~8)} & \textbf{PASCAL VOC $\text{MSE}_{syn}$} $\downarrow$ & \textbf{Stable Diffusion $\text{MSE}_{syn}$} $\downarrow$ & \textbf{Constraint Error Reduction} $\uparrow$ \\
\midrule
 $\lambda_{syn}=0$ & $7.152 \times 10^{-4}$ & $8.579 \times 10^{-4}$ & Baseline \\
 $\lambda_{syn}=10000$ & $\mathbf{4.862 \times 10^{-4}}$ & $\mathbf{6.875 \times 10^{-4}}$ & \textbf{32.01\% (VOC) / 19.85\% (SD)} \\
\bottomrule
\bottomrule
\end{tabular}%
}
}
\end{table}

\section{Conclusion}
\label{sec:conclusion}

In this paper, we have proposed a paradigm shift from empirical fitting to verifiable proactive image forensics. We have introduced Continuous Syndrome Forensics (CSF), which extends classical discrete error-correction codes to the continuous spatial domain to establish a rigorous algebraic foundation. To bridge this idealized theory and the physical reality of natural images, we have developed SyndromeMark as a network-augmented solver. By leveraging continuous syndrome residuals as algebraically-anchored spatial priors, SyndromeMark resolves internal texture leakage and navigates the underdetermined ambiguity of large-area manipulations via semantic reconstruction. Extensive evaluations demonstrate that this neuro-algebraic synergy achieves robust localization and high-PSNR reconstruction over general proactive baselines while remaining resilient against severe distortions.

\subsection*{AI Use Statement}
In this work, we used generative AI tools to assist in the writing of proofs and generate synthetic datasets. We have not used generative AI tools to help develop theoretical models or conceptual frameworks, formulate mathematical claims, provide critical ingredients for proving mathematical claims, propose or refine hypotheses, design or provide feedback on research methodology or experiments, implement methods, assist with translation, clean and reformat datasets, support qualitative and thematic data analysis, or interpret results.
Additionally, we used generative AI tools to create or edit software code, source/search for information, and edit the research paper to improve readability. We have reviewed all AI-assisted work. Specifically, all AI-edited mathematical proofs and texts were rigorously verified manually to ensure logical correctness, and AI-generated code and training datasets were thoroughly tested and inspected. We take responsibility for the final content of this work, including text, claims or artifacts produced with the aid of generative AI.

\subsection*{Ethics statement}
This work investigates proactive image forensics for academic research using synthetic images and existing image datasets. The proposed method is intended to support image integrity assessment. Its localization outputs may contain errors, and reconstructed content is not guaranteed to reproduce the original image and should not be treated as authentic evidence. We acknowledge potential misuse of manipulation and attack techniques and encourage responsible use that respects privacy and the usage conditions of the underlying datasets and models.

\subsection*{Reproducibility statement}
To facilitate reproducibility, Sections~\ref{sec:system_model}--\ref{sec:syndromemark}
describe the problem formulation, model design, and training objectives. Appendix~\ref{appx:thm} presents the assumptions and proofs of the theoretical results.
Appendix~\ref{appx:implementation} provides implementation details, hyperparameter settings, manipulation and distortion configurations, and training pseudocode. We will publicly release the source code upon acceptance.

\subsection*{Acknowledgments}
The research work described in this paper was conducted in the JC STEM Lab
of Smart City funded by The Hong Kong Jockey Club Charities Trust under Contract 2023-0108. The work was supported in part by the Hong Kong SAR Government under the Global STEM Professorship and Research Talent Hub, by Singapore Ministry of Education (MOE) under the Academic Research Fund (AcRF) Tier 1 Grant R-MA123-R205-0008, by the National Research Foundation Singapore under the AI Singapore Programme (AISG Award No: AISG3-RPGV-2025-019).

\bibliography{iclr2027_conference}

@article{fallis2021epistemic,
  title={The epistemic threat of deepfakes},
  author={Fallis, Don},
  journal={Philosophy \& Technology},
  volume={34},
  number={4},
  pages={623--643},
  year={2021},
  publisher={Springer}
}

@misc{chen2024deepfake,
  author       = {Heather Chen and Kathleen Magramo},
  title        = {Finance worker pays out \$25 million after video call with deepfake ‘chief financial officer’},
  howpublished = {CNN},
  year         = {2024},
  month        = {February},
  day          = {4},
  url          = {https://edition.cnn.com/2024/02/04/asia/deepfake-cfo-scam-hong-kong-intl-hnk}
}

@inproceedings{mirsky2019ct,
  title={{CT-GAN}: Malicious tampering of {3D} medical imagery using deep learning},
  author={Mirsky, Yisroel and Mahler, Tom and Shelef, Ilan and Elovici, Yuval},
  booktitle={28th USENIX Security Symposium (USENIX Security 19)},
  pages={461--478},
  year={2019}
}

@inproceedings{Dataset:CelebA,
  title = {Deep Learning Face Attributes in the Wild},
  author = {Liu, Ziwei and Luo, Ping and Wang, Xiaogang and Tang, Xiaoou},
  booktitle = {Proceedings of International Conference on Computer Vision (ICCV)},
  month = {December},
  year = {2015} 
}

@article{PassiveMVSSNet,
  title={Mvss-net: Multi-view multi-scale supervised networks for image manipulation detection},
  author={Dong, Chengbo and Chen, Xinru and Hu, Ruohan and Cao, Juan and Li, Xirong},
  journal={IEEE Transactions on Pattern Analysis and Machine Intelligence},
  volume={45},
  number={3},
  pages={3539--3553},
  year={2022},
  publisher={IEEE}
}

@inproceedings{ProactiveImmune,
  title={From image to imuge: Immunized image generation},
  author={Ying, Qichao and Qian, Zhenxing and Zhou, Hang and Xu, Haisheng and Zhang, Xinpeng and Li, Siyi},
  booktitle={Proceedings of the 29th ACM international conference on Multimedia},
  pages={3565--3573},
  year={2021}
}

@article{ProactiveImmunePlus,
  title={Learning to immunize images for tamper localization and self-recovery},
  author={Ying, Qichao and Zhou, Hang and Qian, Zhenxing and Li, Sheng and Zhang, Xinpeng},
  journal={IEEE Transactions on Pattern Analysis and Machine Intelligence},
  volume={45},
  number={11},
  pages={13814--13830},
  year={2023},
  publisher={IEEE}
}

@inproceedings{PassiveHiFiNet,
  title={Hierarchical fine-grained image forgery detection and localization},
  author={Guo, Xiao and Liu, Xiaohong and Ren, Zhiyuan and Grosz, Steven and Masi, Iacopo and Liu, Xiaoming},
  booktitle={Proceedings of the IEEE/CVF conference on computer vision and pattern recognition},
  pages={3155--3165},
  year={2023}
}

@inproceedings{BaselineEditGuard,
  title={Editguard: Versatile image watermarking for tamper localization and copyright protection},
  author={Zhang, Xuanyu and Li, Runyi and Yu, Jiwen and Xu, Youmin and Li, Weiqi and Zhang, Jian},
  booktitle={Proceedings of the IEEE/CVF conference on computer vision and pattern recognition},
  pages={11964--11974},
  year={2024}
}

@inproceedings{BaselineOmniGuard,
  title={Omniguard: Hybrid manipulation localization via augmented versatile deep image watermarking},
  author={Zhang, Xuanyu and Tang, Zecheng and Xu, Zhipei and Li, Runyi and Xu, Youmin and Chen, Bin and Gao, Feng and Zhang, Jian},
  booktitle={Proceedings of the Computer Vision and Pattern Recognition Conference},
  pages={3008--3018},
  year={2025}
}

@article{Passive_Reso_disc,
  title={Fast, automatic and fine-grained tampered JPEG image detection via DCT coefficient analysis},
  author={Lin, Zhouchen and He, Junfeng and Tang, Xiaoou and Tang, Chi-Keung},
  journal={Pattern Recognition},
  volume={42},
  number={11},
  pages={2492--2501},
  year={2009},
  publisher={Elsevier}
}

@article{Passive_VisualArtifacts,
  title={Exposing photo manipulation with inconsistent shadows},
  author={Kee, Eric and O'Brien, James F and Farid, Hany},
  journal={ACM Transactions on Graphics (ToG)},
  volume={32},
  number={3},
  pages={1--12},
  year={2013},
  publisher={ACM New York, NY, USA}
}

@article{Passive_NoiseInconsis,
  title={Exposing region splicing forgeries with blind local noise estimation},
  author={Lyu, Siwei and Pan, Xunyu and Zhang, Xing},
  journal={International journal of computer vision},
  volume={110},
  number={2},
  pages={202--221},
  year={2014},
  publisher={Springer}
}

@article{chesney2019deep,
  title={Deep fakes: A looming challenge for privacy, democracy, and national security},
  author={Chesney, Bobby and Citron, Danielle},
  journal={Calif. L. Rev.},
  volume={107},
  pages={1753},
  year={2019},
  publisher={HeinOnline}
}

@book{lin2001error,
  title={Error control coding},
  author={Lin, Shu and Costello, Daniel J and others},
  volume={2},
  year={2001},
  publisher={Prentice hall Scarborough}
}

@article{candes2005decoding,
  title={Decoding by linear programming},
  author={Candes, Emmanuel J and Tao, Terence},
  journal={IEEE transactions on information theory},
  volume={51},
  number={12},
  pages={4203--4215},
  year={2005},
  publisher={IEEE}
}

@inproceedings{zhu2018hidden,
  title={Hidden: Hiding data with deep networks},
  author={Zhu, Jiren and Kaplan, Russell and Johnson, Justin and Fei-Fei, Li},
  booktitle={Proceedings of the European conference on computer vision (ECCV)},
  pages={657--672},
  year={2018}
}

@inproceedings{wengrowski2019light,
  title={Light field messaging with deep photographic steganography},
  author={Wengrowski, Eric and Dana, Kristin},
  booktitle={Proceedings of the IEEE/CVF conference on computer vision and pattern recognition},
  pages={1515--1524},
  year={2019}
}

@inproceedings{tancik2020stegastamp,
  title={Stegastamp: Invisible hyperlinks in physical photographs},
  author={Tancik, Matthew and Mildenhall, Ben and Ng, Ren},
  booktitle={Proceedings of the IEEE/CVF conference on computer vision and pattern recognition},
  pages={2117--2126},
  year={2020}
}

@inproceedings{fang2022pimog,
  title={PIMoG: An effective screen-shooting noise-layer simulation for deep-learning-based watermarking network},
  author={Fang, Han and Jia, Zhaoyang and Ma, Zehua and Chang, Ee-Chien and Zhang, Weiming},
  booktitle={Proceedings of the 30th ACM international conference on multimedia},
  pages={2267--2275},
  year={2022}
}

@inproceedings{bui2025trustmark,
  title={Trustmark: Robust watermarking and watermark removal for arbitrary resolution images},
  author={Bui, Tu and Agarwal, Shruti and Collomosse, John},
  booktitle={Proceedings of the IEEE/CVF International Conference on Computer Vision},
  pages={18629--18639},
  year={2025}
}

@article{Dataset:PASCAL,
  title={The pascal visual object classes (voc) challenge},
  author={Everingham, Mark and Van Gool, Luc and Williams, Christopher KI and Winn, John and Zisserman, Andrew},
  journal={International journal of computer vision},
  volume={88},
  pages={303--338},
  year={2010},
  publisher={Springer}
}

@inproceedings{rombach2022high_stable_diffusion,
  title={High-resolution image synthesis with latent diffusion models},
  author={Rombach, Robin and Blattmann, Andreas and Lorenz, Dominik and Esser, Patrick and Ommer, Bj{\"o}rn},
  booktitle={Proceedings of the IEEE/CVF conference on computer vision and pattern recognition},
  pages={10684--10695},
  year={2022}
}

@article{beck2009fast,
  title={A fast iterative shrinkage-thresholding algorithm for linear inverse problems},
  author={Beck, Amir and Teboulle, Marc},
  journal={SIAM journal on imaging sciences},
  volume={2},
  number={1},
  pages={183--202},
  year={2009},
  publisher={SIAM}
}

@inproceedings{PassiveRelayformer,
  title={RelayFormer: A Unified Local-Global Attention Framework for Scalable Image and Video Manipulation Localization},
  author={Huang, Wen and Yang, Jiarui and Dai, Tao and Li, Jiawei and Zhan, Shaoxiong and Wang, Bin and Xia, Shu-Tao},
  booktitle={International Conference on Learning Representations},
  year={2026}
}

@article{zhao2024invisible,
  title={Invisible image watermarks are provably removable using generative ai},
  author={Zhao, Xuandong and Zhang, Kexun and Su, Zihao and Vasan, Saastha and Grishchenko, Ilya and Kruegel, Christopher and Vigna, Giovanni and Wang, Yu-Xiang and Li, Lei},
  journal={Advances in neural information processing systems},
  volume={37},
  pages={8643--8672},
  year={2024}
}

@inproceedings{liu2025image,
  title={Image watermarks are removable using controllable regeneration from clean noise},
  author={Liu, Yepeng and Song, Yiren and Ci, Hai and Zhang, Yu and Wang, Haofan and Shou, Mike Zheng and Bu, Yuheng},
  booktitle={International Conference on Learning Representations},
  volume={2025},
  pages={87310--87327},
  year={2025}
}

@article{donoho2006compressed,
  title={Compressed sensing},
  author={Donoho, David L},
  journal={IEEE Transactions on information theory},
  volume={52},
  number={4},
  pages={1289--1306},
  year={2006},
  publisher={IEEE}
}

@inproceedings{milletari2016v,
  title={V-net: Fully convolutional neural networks for volumetric medical image segmentation},
  author={Milletari, Fausto and Navab, Nassir and Ahmadi, Seyed-Ahmad},
  booktitle={2016 fourth international conference on 3D vision (3DV)},
  pages={565--571},
  year={2016},
  organization={Ieee}
}

@inproceedings{lin2017focal,
  title={Focal loss for dense object detection},
  author={Lin, Tsung-Yi and Goyal, Priya and Girshick, Ross and He, Kaiming and Doll{\'a}r, Piotr},
  booktitle={Proceedings of the IEEE international conference on computer vision},
  pages={2980--2988},
  year={2017}
}

@inproceedings{zhao2025sok,
  title={Sok: Watermarking for ai-generated content},
  author={Zhao, Xuandong and Gunn, Sam and Christ, Miranda and Fairoze, Jaiden and Fabrega, Andres and Carlini, Nicholas and Garg, Sanjam and Hong, Sanghyun and Nasr, Milad and Tramer, Florian and others},
  booktitle={2025 IEEE Symposium on Security and Privacy (SP)},
  pages={2621--2639},
  year={2025},
  organization={IEEE}
}

@inproceedings{an2025decoder,
  title={Decoder gradient shield: Provable and high-fidelity prevention of gradient-based box-free watermark removal},
  author={An, Haonan and Hua, Guang and Fang, Zhengru and Xu, Guowen and Rahardja, Susanto and Fang, Yuguang},
  booktitle={Proceedings of the Computer Vision and Pattern Recognition Conference},
  pages={13424--13433},
  year={2025}
}

@article{an2026decoder,
  title={Decoder Gradient Shields: A Family of Provable and High-Fidelity Methods Against Gradient-Based Box-Free Watermark Removal},
  author={An, Haonan and Hua, Guang and Du, Wei and Cao, Hangcheng and Tao, Yihang and Xu, Guowen and Rahardja, Susanto and Fang, Yuguang},
  journal={IEEE Transactions on Dependable and Secure Computing},
  year={2026},
  publisher={IEEE}
}

@inproceedings{ProactiveRecoverMark,
  title={RecoverMark: Robust Watermarking for Localization and Recovery of Manipulated Faces},
  author={An, Haonan and Ye, Xiaohui and Hua, Guang and Tao, Yihang and Cao, Hangcheng and Yu, Xiangyu and Fang, Yuguang},
  booktitle={The IEEE/CVF Conference on Computer Vision and Pattern Recognition},
  year={2026}
}

@inproceedings{madry2018towards,
  title={Towards Deep Learning Models Resistant to Adversarial Attacks},
  author={Madry, Aleksander and Makelov, Aleksandar and Schmidt, Ludwig and Tsipras, Dimitris and Vladu, Adrian},
  booktitle={International Conference on Learning Representations},
  year={2018}
}

@inproceedings{ronneberger2015u,
  title={U-net: Convolutional networks for biomedical image segmentation},
  author={Ronneberger, Olaf and Fischer, Philipp and Brox, Thomas},
  booktitle={International Conference on Medical image computing and computer-assisted intervention},
  pages={234--241},
  year={2015},
  organization={Springer}
}

@inproceedings{PassiveSida,
  title={Sida: Social media image deepfake detection, localization and explanation with large multimodal model},
  author={Huang, Zhenglin and Hu, Jinwei and Li, Xiangtai and He, Yiwei and Zhao, Xingyu and Peng, Bei and Wu, Baoyuan and Huang, Xiaowei and Cheng, Guangliang},
  booktitle={Proceedings of the Computer Vision and Pattern Recognition Conference},
  pages={28831--28841},
  year={2025}
}

@inproceedings{sheng2026weakly,
  title={Weakly-supervised image forgery localization via vision-language collaborative reasoning framework},
  author={Sheng, Ziqi and Wu, Junyan and Lu, Wei and Zhou, Jiantao},
  booktitle={Proceedings of the AAAI Conference on Artificial Intelligence},
  volume={40},
  pages={988--996},
  year={2026}
}

@inproceedings{li2025m2rl,
  title={M$^2$RL-Net: Multi-View and Multi-Level Relation Learning Network for Weakly-Supervised Image Forgery Detection},
  author={Li, Jiafeng and Wen, Ying and He, Lianghua},
  booktitle={Proceedings of the AAAI Conference on Artificial Intelligence},
  volume={39},
  pages={4743--4751},
  year={2025}
}

@inproceedings{albarqawi2026vigtext,
  title={ViGText: Deepfake Image Detection with Vision-Language Model Explanations and Graph Neural Networks},
  author={ALBarqawi, Ahmad and Nazzal, Mahmoud and Khalil, Issa and Khreishah, Abdallah and Phan, NhatHai},
  booktitle={Proceedings of the Network and Distributed System Security (NDSS) Symposium},
  year={2026},
  organization={Internet Society}
}

@inproceedings{tan2024rethinking,
  title={Rethinking the up-sampling operations in cnn-based generative network for generalizable deepfake detection},
  author={Tan, Chuangchuang and Zhao, Yao and Wei, Shikui and Gu, Guanghua and Liu, Ping and Wei, Yunchao},
  booktitle={Proceedings of the IEEE/CVF conference on computer vision and pattern recognition},
  pages={28130--28139},
  year={2024}
}

@article{nightingale2022ai,
  title={AI-synthesized faces are indistinguishable from real faces and more trustworthy},
  author={Nightingale, Sophie J and Farid, Hany},
  journal={Proceedings of the National Academy of Sciences},
  volume={119},
  number={8},
  pages={e2120481119},
  year={2022},
  publisher={National Academy of Sciences}
}

@inproceedings{frank2024representative,
  title={A representative study on human detection of artificially generated media across countries},
  author={Frank, Joel and Herbert, Franziska and Ricker, Jonas and Sch{\"o}nherr, Lea and Eisenhofer, Thorsten and Fischer, Asja and D{\"u}rmuth, Markus and Holz, Thorsten},
  booktitle={2024 IEEE Symposium on Security and Privacy (SP)},
  pages={55--73},
  year={2024},
  organization={IEEE}
}

@inproceedings{kassis2025unmarker,
  title={UnMarker: a universal attack on defensive image watermarking},
  author={Kassis, Andre and Hengartner, Urs},
  booktitle={2025 IEEE Symposium on Security and Privacy (SP)},
  pages={2602--2620},
  year={2025},
  organization={IEEE}
}

@article{filler2011minimizing,
  title={Minimizing additive distortion in steganography using syndrome-trellis codes},
  author={Filler, Tom{\'a}{\v{s}} and Judas, Jan and Fridrich, Jessica},
  journal={IEEE Transactions on Information Forensics and Security},
  volume={6},
  number={3},
  pages={920--935},
  year={2011},
  publisher={IEEE}
}

@article{wang2004image,
  title={Image quality assessment: from error visibility to structural similarity},
  author={Wang, Zhou and Bovik, Alan C and Sheikh, Hamid R and Simoncelli, Eero P},
  journal={IEEE transactions on image processing},
  volume={13},
  number={4},
  pages={600--612},
  year={2004},
  publisher={IEEE}
}

@article{wright2008robust,
  title={Robust face recognition via sparse representation},
  author={Wright, John and Yang, Allen Y and Ganesh, Arvind and Sastry, S Shankar and Ma, Yi},
  journal={IEEE transactions on pattern analysis and machine intelligence},
  volume={31},
  number={2},
  pages={210--227},
  year={2008},
  publisher={IEEE}
}

@inproceedings{zhang2018unreasonable,
  title={The unreasonable effectiveness of deep features as a perceptual metric},
  author={Zhang, Richard and Isola, Phillip and Efros, Alexei A and Shechtman, Eli and Wang, Oliver},
  booktitle={Proceedings of the IEEE conference on computer vision and pattern recognition},
  pages={586--595},
  year={2018}
}

@inproceedings{wang2022objectformer,
  title={Objectformer for image manipulation detection and localization},
  author={Wang, Junke and Wu, Zuxuan and Chen, Jingjing and Han, Xintong and Shrivastava, Abhinav and Lim, Ser-Nam and Jiang, Yu-Gang},
  booktitle={2022 IEEE/CVF Conference on Computer Vision and Pattern Recognition (CVPR)},
  pages={2354--2363},
  year={2022},
  organization={IEEE}
}

@inproceedings{guillaro2023trufor,
  title={Trufor: Leveraging all-round clues for trustworthy image forgery detection and localization},
  author={Guillaro, Fabrizio and Cozzolino, Davide and Sud, Avneesh and Dufour, Nicholas and Verdoliva, Luisa},
  booktitle={2023 IEEE/CVF conference on computer vision and pattern recognition (CVPR)},
  pages={20606--20615},
  year={2023},
  organization={IEEE}
}

@inproceedings{zhu2025mesoscopic,
  title={Mesoscopic insights: orchestrating multi-scale \& hybrid architecture for image manipulation localization},
  author={Zhu, Xuekang and Ma, Xiaochen and Su, Lei and Jiang, Zhuohang and Du, Bo and Wang, Xiwen and Lei, Zeyu and Feng, Wentao and Pun, Chi-Man and Zhou, Ji-Zhe},
  booktitle={Proceedings of the AAAI conference on artificial intelligence},
  volume={39},
  pages={11022--11030},
  year={2025}
}

@article{li2026prototype,
  title={Prototype Memory-based Neighboring Feature Fusion Network for Image Manipulation Localization},
  author={Li, Songlin and Guo, Zhiqing and Miao, Changtao and Yang, Wenzhong and Wang, Liejun and Yang, Gaobo and Liao, Xin},
  journal={IEEE Transactions on Circuits and Systems for Video Technology},
  year={2026},
  publisher={IEEE}
}

@InProceedings{Wu_2026_CVPR,
    author    = {Wu, Junjiang and Wang, Liejun and Guo, Zhiqing},
    title     = {All in One: Unifying Deepfake Detection, Tampering Localization, and Source Tracing with a Robust Landmark-Identity Watermark},
    booktitle = {Proceedings of the IEEE/CVF Conference on Computer Vision and Pattern Recognition (CVPR)},
    month     = {June},
    year      = {2026},
    pages     = {14106-14115}
}
\bibliographystyle{iclr2027_conference}

\newpage
\appendix

\begin{center}
    {\Large \textbf{Appendix for: Continuous Syndrome Forensics \\ for Proactive Image Manipulation Localization and Reconstruction}}
\end{center}

\vspace{1em}
\noindent\rule{\textwidth}{1pt}
\vspace{-1.5em}

\addtocontents{toc}{\protect\setcounter{tocdepth}{3}}
\tableofcontents

\vspace{0.5em}
\noindent\rule{\textwidth}{1pt}
\vspace{2em}

\newpage

\section{Comprehensive Background and Related Works}
\label{appx:related_work}

\subsection{Deep Image Watermark \& Proactive Forensics}
\label{sec:background_watermark}
Deep image watermarking primarily serves as a tool for ownership verification and misuse tracing, safeguarding the intellectual property of image assets \citep{an2025decoder, kassis2025unmarker, zhao2025sok, an2026decoder}. Previously, the primary research has focused on enhancing the robustness and generalization of watermarks against complex, real-world distortions. For instance, HiDDeN \citep{zhu2018hidden} enhances watermark robustness by incorporating a distortion layer with differentiable JPEG compression. LFM \citep{wengrowski2019light} achieves robust watermarking in screen-camera scenarios through large-scale image training, while StegaStamp \citep{tancik2020stegastamp} addresses the physical distortions and generalization challenges inherent in print-camera settings. Furthermore, PIMoG \citep{fang2022pimog} resolves issues related to Moiré patterns and screen reflections specifically encountered in screen-camera captures. More recently, TrustMark \citep{bui2025trustmark} addresses the scalability issue by introducing a universal framework compatible with arbitrary-resolution images.

Meanwhile, some research has noticed that watermarking can act as a proactive defense in image forensics, addressing the fundamental limitations of passive forensics \citep{PassiveMVSSNet, PassiveHiFiNet, PassiveRelayformer}, which heavily rely on prior knowledge of manipulation traces and often fail under post-processing. Even when recent robust passive localization architectures (such as ObjectFormer~\citep{wang2022objectformer}, TruFor~\citep{guillaro2023trufor},  Mesorch~\citep{zhu2025mesoscopic}, and PNF-Net~\citep{li2026prototype}) improve resilience against compression and noise, they still operate under an alarm-without-rescue paradigm and cannot verify active copyright ownership or recover corrupted content. By preemptively embedding redundant signals, proactive frameworks are designed to enable precise manipulation localization and, in some cases, content reconstruction. However, existing methods exhibit critical vulnerabilities. Frameworks focusing primarily on localization, such as EditGuard \citep{BaselineEditGuard} and OmniGuard \citep{BaselineOmniGuard}, employ a dual-watermark strategy. However, their reliance on fragile watermarks for localization leaves them highly susceptible to global distortions and watermark removal attacks, a vulnerability further exacerbated by the severe mutual interference caused by co-embedding the robust signal for ownership verification. Methods that extend to image content reconstruction, such as Imuge \citep{ProactiveImmune} and Imuge+ \citep{ProactiveImmunePlus}, are similarly built upon fragile embedding mechanisms, causing the entire process to collapse under common post-processing. While recent frameworks like LIDMark~\citep{Wu_2026_CVPR} and RecoverMark \citep{ProactiveRecoverMark} attempt to achieve robust manipulation localization and semantic reconstruction by embedding salient facial features or landmark coordinates, they rely on a strong assumption that the background remains semantically unmanipulated (or detect edits via sparse 68-landmark displacement consistency without dense pixel-level segmentation masks or RGB content reconstruction, as in LIDMark) and are strictly limited to domain-specific scenarios (e.g., facial deepfakes). Most importantly, all these existing proactive defenses rely on empirical fitting without offering theoretical analysis for verifiable localization or reconstruction, directly motivating our proposed paradigm shift.

\subsection{From Block Codes to Continuous Syndromes}
\label{sec:background_ecc}

The core theoretical inspiration of our paradigm stems from classical Systematic Linear Block Codes (SLBC), a primary category of error-correction codes in digital communications \citep{lin2001error, filler2011minimizing}. In a discrete finite field (e.g., Galois Field $\mathbb{F}_2$), an SLBC encodes a $K$-bit message ${x}$ into an $N$-bit codeword ${c} \in \mathbb{F}_2^N$. A critical feature of a systematic code is that the original message is preserved unaltered, with $(N-K)$ parity bits $p$ simply appended, such that $c =[x \mid p]$. Mathematically, this establishes an algebraic constraint using a parity-check matrix $\Phi \in \mathbb{F}_2^{(N-K) \times N}$, ensuring that any valid codeword satisfies $\Phi c^\top =0$. When transmitting through a noisy channel, the received signal becomes $y = c + \epsilon$, where ${\epsilon}$ represents sparse bit-flip errors. The receiver can locate and recover these errors by calculating the syndrome vector ${z} = {\Phi} {y}^\top = {\Phi} ({c} + {\epsilon})^\top = {\Phi} {\epsilon}^\top$. This elegant operation annihilates the massive message to strictly isolate the sparse error. The correction capacity is bounded by the minimum Hamming distance $d_{min}$, guaranteeing the exact reconstruction of up to $t = \lfloor (d_{min}-1)/2 \rfloor$ bit flips \citep{lin2001error}.

We draw a fundamental analogy between SLBC and proactive image forensics. The original host image acts as the systematic message that must remain visually similar, the proactive injected redundancy serves as the parity injection, and malicious image manipulations and distortions correspond to the bit-flip errors. Consequently, by validating the received image against a continuous secret check matrix, we can extract an error map that mirrors the concept of a syndrome. This analogy provides a highly desirable property: rather than relying on empirical feature extraction to guess tampering locations, we can theoretically compute a syndrome that effectively isolates the manipulation from the complex image background.

Despite its mathematical elegance, directly applying discrete coding theory to natural images is impractical. Natural images are continuous real-valued signals in a high-dimensional manifold. Discrete SLBC operates over finite fields and treats any pixel value deviation as a hard bit-flip. Consequently, it is highly vulnerable to energy-bounded distortions like JPEG compression or random noise, which are ubiquitous in multimedia transmission but do not alter the semantic truth \citep{wang2004image}. This physical reality necessitates a paradigm shift from finite fields to the continuous real field. Previously, the concept of real-number error correction was explored by Candes and Tao \citep{candes2005decoding}, whose pioneering work laid the foundation for compressive sensing \citep{donoho2006compressed} by demonstrating that a continuous real-valued signal can be exactly recovered from sparse arbitrary errors using convex $\ell_1$-minimization, which is a principle later successfully adapted to robust computer vision \citep{wright2008robust}. 

While Candes and Tao established the elegant theoretical foundation for real-field error correction, their methodology was designed for abstract signal transmission over noisy channels rather than multimedia security. Specifically, satisfying theoretical guarantees such as the Restricted Isometry Property (RIP) typically necessitates dense encoding matrices. However, directly applying such dense matrices would severely distort the visual content of an image, violating the fundamental invisibility requirement of proactive forensics. Additionally, classical compressive sensing relies on a strict global sparsity assumption that practical large-area semantic manipulations typically violate. Furthermore, their communication-centric model is built for reliability against blind channel errors, and thus fundamentally lacks the cryptographic key-binding mechanisms required to resist intelligent adversarial forgery. This exact gap between abstract coding theory and adversarial multimedia protection motivates our theoretical formulation. By mathematically modeling the host image as a continuous systematic message subject to an immutable, secret-keyed spatial constraint, we adapt the powerful insight of real-field syndromes into a dedicated paradigm for verifiable image forensics.

\section{Theoretical Analysis for CSF}
\label{appx:thm}

In this section, we provide the formal theoretical analysis that underpins Continuous Syndrome Forensics (CSF). Let the host image be flattened into a vector of $n$ elements, and the global continuous syndrome constraint be defined as $HI_{wm} = G(m)$, where $H \in \mathbb{R}^{d \times n}$ ($d < n$). To avoid the intractable global optimization and error smearing associated with dense projection matrices discussed in classic compressive sensing, CSF structurally restricts $H$ to a sparse block-diagonal topology. 

Specifically, aligning with the formulation in Section~\ref{subsec:csf_design}, the image is partitioned into $B$ non-overlapping local blocks, where each local block contains $n_b = n/B$ elements. The global matrix $H$ is constructed as a block-diagonal matrix $H = \operatorname{diag}(H_{sub}, H_{sub}, \dots, H_{sub})$, where the shared local projection block $H_{sub} \in \mathbb{R}^{d_b \times n_b}$ maps a local image patch to a local syndrome vector of dimension $d_b = d/B$. We note that, unless explicitly stated otherwise, all discussions in this section assume that the exact embedding constraint $HI_{wm} = G(m)$ strictly holds for the pure algebraic analysis.

\subsection{Proposition 1 (Block-wise Spatial Isolation)}
\label{proof:prop1}

A fundamental vulnerability of compressive sensing is error smearing, where localized manipulations mathematically contaminate the entire back-projected spatial map. Proposition~\ref{prop:isolation} formally demonstrates that our block-diagonal topology inherently circumvents this issue, providing an isolated spatial prior for manipulation localization.

\newtheorem{proposition}{Proposition}
\begin{proposition} (Block-wise Spatial Isolation).
Let the composite error across the entire image be $e \in \mathbb{R}^n$. By spatially partitioning the image into $B$ non-overlapping blocks, we define $e_b \in \mathbb{R}^{n_b}$ as the local error vector within the $b$-th block for all $b \in \{1, 2, \dots, B\}$. Consequently, the global error can be represented as the concatenated vector $e = [e_1^\top, e_2^\top, \dots, e_B^\top]^\top$. Under the shared block-diagonal topology $H = \operatorname{diag}(H_{sub}, \dots, H_{sub})$, the back-projected spatial syndrome map $f_{syn} = H^\top (He)$ can be correspondingly partitioned as $f_{syn} = [f_{syn,1}^\top, \dots, f_{syn,B}^\top]^\top$. This global operation decomposes into mutually independent local mappings:
\begin{equation}
    f_{syn,b} = H_{sub}^\top H_{sub} e_b, \quad \forall b \in \{1, 2, \dots, B\}.
\end{equation}
Therefore, the cross-block mathematical interference is exactly zero: $\frac{\partial f_{syn,i}}{\partial e_j} = \mathbf{0}$ for any $i \neq j$.
\label{prop:isolation}
\end{proposition}

\begin{proof}
By the definition of the block-diagonal matrix $H$, its transpose $H^\top$ is identically block-diagonal with $H^\top = \operatorname{diag}(H_{sub}^\top, \dots, H_{sub}^\top)$. The global back-projection can be expanded via block matrix multiplication:
\begin{equation}
    f_{syn} = H^\top H e = 
    \begin{bmatrix}
    H_{sub}^\top H_{sub} & \mathbf{0} & \cdots & \mathbf{0} \\
    \mathbf{0} & H_{sub}^\top H_{sub} & \cdots & \mathbf{0} \\
    \vdots & \vdots & \ddots & \vdots \\
    \mathbf{0} & \mathbf{0} & \cdots & H_{sub}^\top H_{sub}
    \end{bmatrix}
    \begin{bmatrix}
    e_1 \\
    e_2 \\
    \vdots \\
    e_B
    \end{bmatrix}
    =
    \begin{bmatrix}
    H_{sub}^\top H_{sub} e_1 \\
    H_{sub}^\top H_{sub} e_2 \\
    \vdots \\
    H_{sub}^\top H_{sub} e_B
    \end{bmatrix}.
\end{equation}
By matching the $b$-th block component, we obtain $f_{syn,b} = H_{sub}^\top H_{sub} e_b$. Taking the partial derivative of $f_{syn,i}$ with respect to $e_j$ ($i \neq j$) yields a zero matrix. This confirms that any manipulation in block $j$ has no mathematical influence on the spatial residual of block $i$.
\end{proof}

\textbf{Remark:} Rather than relying on strict global sparsity assumptions and intractable global optimization (such as $\ell_1$-minimization) for exact element-level reconstruction, CSF uses Proposition~\ref{prop:isolation} to securely isolate abnormal energy within independent blocks. If an anomaly is detected in $f_{syn,b}$, the tampering is deterministically bounded within the spatial footprint of block $b$. This establishes a robust and noise-isolated spatial prior for LNet to perform subsequent processing.

\subsection{Theorem 1 (Algebraic Resolution Boundary)}
\label{proof:thm1}

Having established the spatial independence of local blocks, we now analyze the theoretical localization capability within a single block. Theorem~\ref{thm:resolution} demonstrates that the algebraic syndrome exhibits a dual-resolution nature, providing a deterministic resolution boundary based on the sparsity of the manipulation.

\newtheorem{theorem}{Theorem}
\begin{theorem} (Algebraic Resolution Boundary).
Let $H_{sub} \in \mathbb{R}^{d_b \times n_b}$ (where $d_b < n_b$) be the local projection matrix. Let $e_b \in \mathbb{R}^{n_b} \setminus \{\mathbf{0}\}$ represent a non-zero local manipulation vector within a specific image block $b$. Assuming zero external noise for the pure algebraic analysis, the generated local syndrome residual $s_b = H_{sub} e_b \in \mathbb{R}^{d_b}$ provides the following dual-resolution guarantees:
\begin{enumerate}
    \item \textbf{Element-level Determinism:} Let $\operatorname{spark}(H_{sub})$ denote the smallest number of linearly dependent columns in $H_{sub}$. If the number of manipulated elements satisfies $\|e_b\|_0 < \operatorname{spark}(H_{sub}) / 2$, then $e_b$ is the mathematically unique sparsest solution to the underdetermined linear system. Consequently, the tampering can be theoretically localized at the exact element level.
    \item \textbf{Block-level Graceful Degradation:} If $\|e_b\|_0 \ge \operatorname{spark}(H_{sub}) / 2$, uniqueness of the sparsest solution is no longer guaranteed by the preceding sufficient condition. However, provided $e_b \notin \mathcal{N}(H_{sub})$, where $\mathcal{N}(H_{sub})$ is the null space of $H_{sub}$, the local syndrome retains a non-zero energy response (i.e., $\|s_b\|_2 > 0$), yielding a nonzero block-level response in the exact, noise-free setting.
\end{enumerate}
\label{thm:resolution}
\end{theorem}

\begin{proof}
\textit{Part 1 (Element-level Determinism):} We prove this by contradiction. Assume there exists an alternative manipulation pattern $e'_b \in \mathbb{R}^{n_b}$ ($e'_b \neq e_b$) that generates the exact same syndrome $s_b$, with its number of non-zero elements also satisfying $\|e'_b\|_0 < \operatorname{spark}(H_{sub})/2$. Subtracting the two equations yields $H_{sub}(e_b - e'_b) = \mathbf{0}$. Let $\delta = e_b - e'_b$ be a non-zero difference vector in the null space of $H_{sub}$. By the triangle inequality for the $\ell_0$ pseudo-norm, we have $\|\delta\|_0 \le \|e_b\|_0 + \|e'_b\|_0 < \operatorname{spark}(H_{sub})$. However, $H_{sub}\delta = \mathbf{0}$ implies that the non-zero elements of $\delta$ linearly combine the corresponding columns of $H_{sub}$ to form a zero vector, implying that these columns are linearly dependent. According to the definition of spark, this requires $\|\delta\|_0 \ge \operatorname{spark}(H_{sub})$. This contradiction confirms that $e_b$ is the unique sparsest solution.

\textit{Part 2 (Block-level Graceful Degradation):} When the sparsity condition is violated, the uniqueness of the sparsest solution is no longer guaranteed. However, the vector $e_b$ generates a zero syndrome (i.e., $s_b = \mathbf{0}$) if and only if $e_b \in \mathcal{N}(H_{sub})$. Since the condition explicitly states $e_b \notin \mathcal{N}(H_{sub})$, the matrix-vector multiplication yields a non-zero syndrome vector, resulting in an observable energy response $\|s_b\|_2 > 0$. This confirms the anomaly at the block level regardless of internal sparsity.
\end{proof}

\textbf{Remark:} This theorem provides sufficient conditions for sparse-error identifiability and characterizes nonzero block responses in our local projection setting. As detailed in Appendix~\ref{appx:implementation}, our spatial block consists of a $2 \times 2$ RGB patch, yielding a flattened input vector of $n_b = 12$ elements, mapped to an 8-dimensional local syndrome ($d_b = 8$). If the learned $8 \times 12$ matrix $H_{sub}$ is full spark, then $spark(H_{sub})=d_b + 1 = 9$. Under this condition, Theorem~\ref{thm:resolution} guarantees uniqueness of the sparsest error solution when at most four scalar elements within a block are manipulated. However, realistic semantic manipulations typically exceed the threshold. Beyond this sufficient sparsity condition, Theorem~\ref{thm:resolution} still establishes a nonzero block response for errors outside the local null space in the exact, noise-free setting.

\subsection{Theorem 2 (Deterministic Subspace Projection Bounds)}
\label{proof:thm2}

As discussed in Section~\ref{sec:problem_formulation}, our framework must manage energy-bounded global distortions. Here, we derive a deterministic lower bound for the back-projected syndrome that depends on the tampering magnitude, its alignment with the projection row space, and the noise magnitude.

\begin{theorem} (Deterministic Subspace Projection Bounds).
Let $H_{sub} \in \mathbb{R}^{d_b \times n_b}$ (where $d_b < n_b$) be the local projection matrix satisfying the semi-orthogonal constraint $H_{sub} H_{sub}^\top = I_{d_b}$. Within any local block $b$, let the composite error be $e_b = e_{t,b} + e_{n,b} \in \mathbb{R}^{n_b}$, where $e_{t,b}$ is the localized tampering vector and $e_{n,b}$ represents an arbitrary external noise vector. The back-projected local syndrome residual $f_{syn,b} = H_{sub}^\top H_{sub} (e_{t,b} + e_{n,b})$ satisfies the following energy lower bound:
\begin{equation}
    \|f_{syn,b}\|_2 \ge \|e_{t,b}\|_2 \cos \theta_b - \|e_{n,b}\|_2,
\end{equation}
where $\theta_b \in [0, \pi/2]$ is the principal angle between $e_{t,b}$ and the row space of $H_{sub}$.
\label{thm:energy_bound}
\end{theorem}

\begin{proof}
Let the projection operator be denoted as $P_{sub} = H_{sub}^\top H_{sub}$. Because the semi-orthogonal parameterization explicitly enforces $H_{sub} H_{sub}^\top = I_{d_b}$, we can expand the squared operator as $P_{sub}^2 = H_{sub}^\top (H_{sub} H_{sub}^\top) H_{sub} = H_{sub}^\top I_{d_b} H_{sub} = P_{sub}$. Furthermore, its transpose evaluates to $P_{sub}^\top = (H_{sub}^\top H_{sub})^\top = H_{sub}^\top (H_{sub}^\top)^\top = H_{sub}^\top H_{sub} = P_{sub}$. These two derived properties ($P_{sub}^2 = P_{sub}$ and $P_{sub}^\top = P_{sub}$) mathematically confirm that $P_{sub}$ acts as a symmetric orthogonal projector onto the row space of $H_{sub}$.

By applying the reverse triangle inequality to the projected composite error, we obtain:
\begin{equation}
    \|f_{syn,b}\|_2 = \|P_{sub} (e_{t,b} + e_{n,b})\|_2 \ge \|P_{sub} e_{t,b}\|_2 - \|P_{sub} e_{n,b}\|_2.
\end{equation}
For the noise component $e_{n,b}$, since the spectral norm of an orthogonal projector is exactly 1 (i.e., $\|P_{sub}\|_2 = 1$), it acts as a non-expansive mapping: $\|P_{sub} e_{n,b}\|_2 \le \|e_{n,b}\|_2$. Consequently, we have $- \|P_{sub} e_{n,b}\|_2 \ge - \|e_{n,b}\|_2$.

For the tampering component $e_{t,b}$, its projection onto the row space of $H_{sub}$ geometrically forms a right triangle with its orthogonal complement. The Euclidean length of this projected vector evaluates exactly to $\|P_{sub} e_{t,b}\|_2 = \|e_{t,b}\|_2 \cos \theta_b$.

Substituting these two geometric derivations into the reverse triangle inequality directly yields the stated lower bound: $\|f_{syn,b}\|_2 \ge \|e_{t,b}\|_2 \cos \theta_b - \|e_{n,b}\|_2$.
\end{proof}

\textbf{Remark:}
The projection operator is non-expansive for both tampering and noise. Under the assumed magnitude gap between tampering and external distortions, Theorem~\ref{thm:energy_bound} helps explain when a
tampering response can remain distinguishable in the residual domain. Specifically, the lower bound is positive provided that $\|e_{t,b}\|_2 \cos\theta_b > \|e_{n,b}\|_2$. Thus, a large tampering magnitude is favorable, but its alignment with the projection row space also matters. Under exact embedding, this condition ensures a nonzero residual despite the bounded noise. In practice, embedding mismatch also
contributes to the residual, which LNet uses together with RGB context for localization.

\subsection{Theorem 3 (Critical Rank Condition)}
\label{proof:thm3}

In Theorem~\ref{thm:rank}, we formalize the limitation on reconstructing the original image content solely through algebraic equations.

\begin{theorem} (Critical Rank Condition).
Let $H_{sub} \in \mathbb{R}^{d_b \times n_b}$ (where $d_b < n_b$) be the local projection matrix. Within a local block $b$, let the $n_b$ scalar elements of the watermarked image $I_{wm,b} \in \mathbb{R}^{n_b}$ be partitioned into a manipulated set $M$ (where $|M| = k$) and an untouched set $U$ (where $|U| = n_b-k$). This yields a vector representation $I_{wm,b} = [I_M^\top, I_U^\top]^\top$ and a corresponding column partition of the projection matrix $H_{sub} = [H_M, H_U]$, where $H_M \in \mathbb{R}^{d_b \times k}$. Given the known untouched elements $I_U$, the original values of the manipulated elements $I_M$ can be uniquely recovered solely via the algebraic constraint $H_{sub} I_{wm,b} = G(m)_b$ if and only if $\operatorname{rank}(H_M) = k$.
\label{thm:rank}
\end{theorem}

\begin{proof}
The fundamental algebraic constraint for the local block dictates $H_{sub} I_{wm,b} = G(m)_b$. Expanding this equation using the spatial block partitions yields $H_M I_M + H_U I_U = G(m)_b$. Isolating the unknown elements $I_M$, we reduce the task to solving the linear system:
\begin{equation}
    H_M I_M = G(m)_b - H_U I_U.
\end{equation}

\textit{Sufficiency:} If $\operatorname{rank}(H_M) = k$, which inherently requires $k \le d_b$, the Gram matrix $H_M^\top H_M$ is full-rank and invertible. This yields a unique analytical solution: $I_M = (H_M^\top H_M)^{-1} H_M^\top (G(m)_b - H_U I_U)$.

\textit{Necessity:} If $\operatorname{rank}(H_M) < k$, which inevitably occurs when the number of manipulated elements exceeds the local syndrome dimension ($k > d_b$), the Rank-Nullity Theorem indicates that the null space $\mathcal{N}(H_M)$ has a strictly positive dimension. Any alternative configuration $I'_{M} = I_M + z$ (where $z \in \mathcal{N}(H_M) \setminus \{\mathbf{0}\}$) also satisfies $H_M I'_{M} = G(m)_b - H_U I_U$, yielding an infinite number of valid mathematical solutions.
\end{proof}

\textbf{Remark:} When large-area image manipulations occur, the number of manipulated elements $k$ easily exceeds the local syndrome dimension $d_b$. Under this condition, the linear system becomes underdetermined. The linear constraints alone do not select a unique or perceptually plausible reconstruction. This mathematical ambiguity shows that navigating this infinite solution space requires additional priors or constraints, directly motivating the integration of the semantic Reconstruction Network (RNet) in our proposed SyndromeMark framework.

\section{Implementation Details and Pseudocode}
\label{appx:implementation}

\subsection{Network Architecture and Hyperparameters} 
The shared local projection $H_{sub}$ is implemented via non-overlapping $2 \times 2$ convolutions (stride 2). For RGB images, this maps a local spatial patch to a flattened input vector of $n_b = 12$ scalar elements, which is then projected to a local syndrome of dimension $d_b = 8$. The watermark message length is set to $L=128$. For the network components, we employ commonly used U-Net~\citep{ronneberger2015u} backbones for both LNet and RNet. The entire framework is optimized by the Adam optimizer with a learning rate of $0.0002$ and a batch size of $16$ on a single NVIDIA RTX 5000 Ada GPU. The watermark message $m \in \{0, 1\}^{128}$ is a randomly sampled binary identifier composed of independent $\text{Bernoulli}(0.5)$ entries ($0.001953$ bits per pixel at $256\times 256$ resolution), sampled dynamically per batch during training and fixed per test image during evaluation. Across the three training phases, Phase 1 (Equation~\ref{eq:phase1_loss}) employs a 100-epoch curricular schedule (warming up with $\lambda_{fid}=1, \lambda_{wm}=100, \lambda_{syn}=1$ for 30 epochs, linearly transitioning over 40 epochs, and converging at $\lambda_{fid}=100, \lambda_{wm}=1, \lambda_{syn}=10000$ with LPIPS weight fixed at $0.1$). Phase 2 (Equation~\ref{eq:phase2}) uses $\lambda_{dice}=1.0$ and $\lambda_{focal}=1.0$, while Phase 3 (Equation~\ref{eq:phase3}) uses $\lambda_{vis}=1.0$ and $\lambda_{syn}=10000$.


\subsection{Configuration of Manipulations and Distortions} 

Malicious manipulations involve randomly located $10\%$--$50\%$ area modifications for splicing and copy-move edits, alongside localized InstructPix2Pix facial attribute edits for deepfake generation on CelebA (which naturally occupy $0.798\%$ of image pixels on average). The applied external distortions comprise: patch removal covering $10\%$--$20\%$ of the image area, Gaussian blur with a kernel size of $5 \times 5$ and a standard deviation of $\sigma=1.0$, Gaussian noise with a zero mean and a standard deviation of $\sigma=0.05$, and JPEG compression with a quality factor of $40$.

\textbf{Dataset Splits and Mask Binarization.} All images are standardized to $256\times 256$ RGB. The synthetic dataset is generated via Stable Diffusion 2.1 using diverse natural-scene prompts, partitioned into $5000$ training images, $100$ validation images, and $100$ test images (plus an independent pool of $3000$ calibration and $1000$ confirmation images for threshold verification, with zero overlap across splits). For zero-shot evaluation, we randomly sample images from the official PASCAL VOC training split and facial InstructPix2Pix-edited samples (retaining valid localized edits while excluding failed or globally distorted generations) from the official CelebA training split; neither split is ever seen by SyndromeMark during training or calibration.
For CelebA deepfakes, binary ground-truth masks $M_{gt} \in \{0, 1\}$ are constructed by computing the normalized mean absolute RGB difference between the original and InstructPix2Pix-edited images, applying the $99$th-percentile threshold within the face region bounded below by $0.02$, and refining via $5\times 5$ dilation, $3\times 3$ erosion, and connected-component filtering.

\begin{algorithm}[!t]
\caption{Training Pipeline of SyndromeMark}
\label{alg:syndromemark}
\begin{algorithmic}[1]
\REQUIRE Original image $I_{ori}$, Message $m$, Constraint generator $G(\cdot)$.
\STATE \textbf{// Phase 1: Proactive Embedding (Joint Optimization)}
\STATE Apply orthogonal parameterization to local projection weights $H_{sub}$ to implicitly construct a global semi-orthogonal projection matrix $H$ (satisfying $H H^\top = I_d$).
\STATE $I_{wm} \leftarrow Enc(I_{ori} \oplus MLP(m))$.
\STATE $I_{dist} \leftarrow \text{Distortion}(I_{wm})$ (e.g., adding JPEG or Noise).
\STATE $\hat{m} \leftarrow Dec(I_{dist})$.
\STATE Compute embedding loss: $\mathcal{L}_{embed} = \lambda_{fid}\mathcal{L}_{fid} + \lambda_{wm}\mathcal{L}_{wm} + \lambda_{syn}\|H I_{wm} - G(m)\|_2^2$.
\STATE Update $Enc$, $MLP$, $Dec$, and $H_{sub}$ via gradient descent.
\STATE 
\STATE \textbf{// Phase 2: Forensic Networks (LNet \& RNet Training)}
\STATE \textbf{Simulate Attack:} $I_{atk} \leftarrow I_{wm} + e_{tamper} + e_{noise}$.
\STATE Compute global continuous syndrome residual: $s \leftarrow H I_{atk} - G(m)$.
\STATE Back-project to continuous spatial prior: $f_{syn} \leftarrow H^\top s$.
\STATE Predict manipulation mask: $\hat{M} \leftarrow \text{LNet}(I_{atk} \oplus |f_{syn}| \oplus |f_{syn}|^2)$.
\STATE Reconstruct semantic content: 
       $I_{rec} \leftarrow I_{atk} \odot (1 - \hat{M}) + \text{RNet}\Big(I_{atk} \odot (1 - \hat{M}) \oplus \hat{M}\Big) \odot \hat{M}$.
\STATE Compute forensic losses: $\mathcal{L}_{phase2}$ (for LNet) and $\mathcal{L}_{rec}$ (for RNet).
\STATE Update LNet and RNet via gradient descent.
\end{algorithmic}
\end{algorithm}

\textbf{Evaluation Metrics and Baseline Protocols.} In Table~\ref{tab:root_trust_robustness}, spatial SNR (in dB) is computed on the pixel grid using $E(x) = \frac{1}{3}\sum_{c=1}^3 f_{syn,c}(x)^2$ and the ground-truth mask $M_{gt}(x) \in \{0, 1\}$ as $\text{SNR}_{spatial} = 10\log_{10}((P_{in}+10^{-12})/(P_{out}+10^{-12}))$, where $P_{in}$ and $P_{out}$ denote the mean residual energy inside and outside $M_{gt}(x)$. For localization, predicted probability maps are binarized at the canonical threshold $\tau=0.50$ across all main tables; an independent calibration study ($\text{FPR} \le 5\%$ on clean distorted images, yielding $\tau=0.7020$) confirms that F1 scores remain stable across thresholds ($|\Delta| < 0.003$ on all benchmarks). Reconstruction PSNR and LPIPS are evaluated over whole-image RGB pixels. All passive and proactive baselines are evaluated using their official published checkpoints and default decision thresholds.


\subsection{A Note on RecoverMark} 

Unlike our paradigm which offers universal protection, RecoverMark~\citep{ProactiveRecoverMark} operates under the strong domain-specific assumption that original saliency content can be redundantly embedded into the surrounding semantically unmanipulated background. Its reconstruction capability fundamentally hinges on this strict definition of saliency and background. Consequently, the comparison with RecoverMark is specifically restricted to facial deepfake scenarios (CelebA dataset), as its architecture is intrinsically not designed to handle the unconstrained object-to-background images found in general tampering datasets like PASCAL VOC~\citep{Dataset:PASCAL}.

\subsection{Algorithmic Workflow} 
Algorithm~\ref{alg:syndromemark} summarizes the end-to-end training pipeline of SyndromeMark. Note that the hard orthogonal parameterization of the projection weights guarantees that the semi-orthogonal constraint $H_{sub}H_{sub}^\top = I_{d_b}$ remains strictly satisfied throughout all gradient updates in the continuous parameter space.

\section{Extended Experimental Results}
\label{appx:extended_results}
In this section, we provide comprehensive experimental results that supplement the main text, including full quantitative evaluations, additional visual comparisons, and a result of the framework's robustness against adaptive surrogate attacks.

\subsection{Additional Qualitative Visualizations}
\label{subsec:appx_qualitative}

We comprehensively evaluate the manipulation localization and semantic reconstruction capabilities of SyndromeMark against state-of-the-art (SOTA) baselines. 

\begin{figure}[!t]
    \centering
    \includegraphics[width=0.70\linewidth]{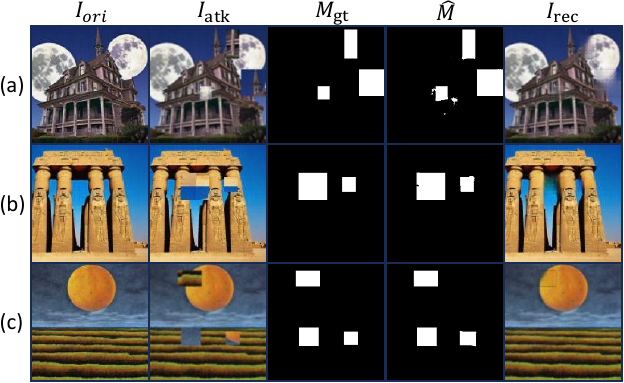}
    \caption{Qualitative results of localization and content reconstruction under copy-move manipulation with various distortions, using random generated images by Stable Diffusion. Rows (a)-(c) illustrate the system's performance against copy-move manipulation under Gaussian blur, Gaussian noise, and JPEG compression, respectively.}
    \label{fig:qualitative_syndromemark}
\end{figure}

\begin{figure}[!t]
    \centering
    \includegraphics[width=0.70\linewidth]{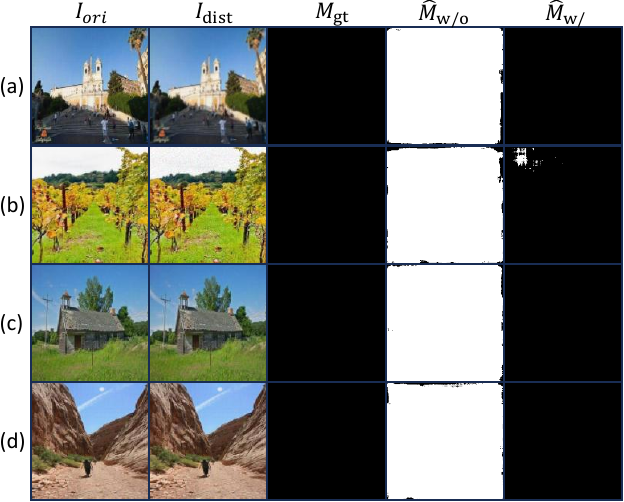}
    \caption{Qualitative results of the false-positive test under various distortions: (a) Gaussian blur, (b) Gaussian noise, (c) JPEG compression, and (d) no distortion.}
    \label{fig:qualitative_false_positive}
\end{figure}

As already illustrated in Figure~\ref{fig:qualitative_comparison} of the main text, SOTA proactive baselines, which typically rely on fragile embeddings, produce inaccurate localization masks when subjected to adversarial post-processing.
In contrast, SyndromeMark successfully maintains precise tamper boundaries and reconstructs visually coherent content. We further demonstrate this capability in Figure~\ref{fig:qualitative_syndromemark}, which presents SyndromeMark's consistent localization and reconstruction performance across a broader range of severe global distortions. Moreover, we conduct a false-positive test in Figure~\ref{fig:qualitative_false_positive}, where protected images undergo pure global distortions without any manipulation. SyndromeMark rarely yields false positives, outputting nearly all-black masks. Conversely, a baseline LNet trained without the syndrome residual prior ($\hat{M}_{w/o}$) incorrectly flags these distortions as malicious tampering, confirming that our algebraic syndrome prior is necessary and effective in preventing false alarms.

\subsection{Full Quantitative Evaluations}
\label{subsec:appx_quant}

\begin{table*}[!t]
\centering
\caption{Demonstration of message extraction robustness ($\text{SR}_\text{E} \uparrow$) and the trade-off between forensic Signal-to-Noise Ratio (SNR $\uparrow$) and visual fidelity (PSNR $\uparrow$) under different distortions against splicing and copy-move manipulations on PASCAL VOC \citep{Dataset:PASCAL} dataset.}
\label{tab:root_trust_robustness}

\resizebox{\textwidth}{!}{%
    \begin{tabular}{
        @{} c | 
        c c | 
        c c | 
        c c | 
        c c | 
        c c c 
        @{}
    }
        \toprule
        \toprule
        \multirow{3}{*}{\boldmath$\lambda_{\text{syn}}$} & \multicolumn{11}{c}{\textbf{Splicing}}  \\
        \cmidrule(l){2-12}
        & \multicolumn{2}{c|}{\textbf{Patch Remove}} & \multicolumn{2}{c|}{\textbf{Gaussian Blur}} & \multicolumn{2}{c|}{\textbf{Gaussian Noise}} & \multicolumn{2}{c|}{\textbf{JPEG}} & \multicolumn{3}{c}{\textbf{No Distortion}} \\
        \cmidrule(l){2-12}
        & {$\textbf{SR}_\textbf{E} \uparrow$} & {\textbf{SNR} $\uparrow$} & {$\textbf{SR}_\textbf{E} \uparrow$} & {\textbf{SNR} $\uparrow$} & {$\textbf{SR}_\textbf{E} \uparrow$} & {\textbf{SNR} $\uparrow$} & {$\textbf{SR}_\textbf{E} \uparrow$} & {\textbf{SNR} $\uparrow$} & {$\textbf{SR}_\textbf{E} \uparrow$} & {\textbf{SNR} $\uparrow$} & {\textbf{PSNR} $\uparrow$} \\
        \midrule
        1     & \databarRatio[softorange]{0.9844} & \databarSNR[softpurple]{0.7921} & \databarRatio[softorange]{1.0000} & \databarSNR[softpurple]{-1.9116} & \databarRatio[softorange]{0.9969} & \databarSNR[softpurple]{5.1756} & \databarRatio[softorange]{0.9969} & \databarSNR[softpurple]{1.2468} & \databarRatio[softorange]{0.9841} & \databarSNR[softpurple]{1.3334} & \databarPSNR[softred]{32.36} \\
        10    & \databarRatio[softorange]{0.9938} & \databarSNR[softpurple]{0.8564} & \databarRatio[softorange]{0.9969} & \databarSNR[softpurple]{-1.3488} & \databarRatio[softorange]{0.9812} & \databarSNR[softpurple]{5.5119} & \databarRatio[softorange]{0.9719} & \databarSNR[softpurple]{1.4086} & \databarRatio[softorange]{1.0000} & \databarSNR[softpurple]{1.3241} & \databarPSNR[softred]{32.74} \\
        100   & \databarRatio[softorange]{1.0000} & \databarSNR[softpurple]{1.9562} & \databarRatio[softorange]{1.0000} & \databarSNR[softpurple]{3.1407} & \databarRatio[softorange]{1.0000} & \databarSNR[softpurple]{9.3517} & \databarRatio[softorange]{0.9969} & \databarSNR[softpurple]{2.8934} & \databarRatio[softorange]{0.9781} & \databarSNR[softpurple]{2.1318} & \databarPSNR[softred]{31.65} \\
        1000  & \databarRatio[softorange]{1.0000} & \databarSNR[softpurple]{4.3725} & \databarRatio[softorange]{1.0000} & \databarSNR[softpurple]{10.0430} & \databarRatio[softorange]{0.9969} & \databarSNR[softpurple]{15.2999} & \databarRatio[softorange]{0.9969} & \databarSNR[softpurple]{7.7159} & \databarRatio[softorange]{0.9844} & \databarSNR[softpurple]{9.0792} & \databarPSNR[softred]{28.60} \\
        10000 & \databarRatio[softorange]{0.9938} & \databarSNR[softpurple]{5.8183} & \databarRatio[softorange]{0.9969} & \databarSNR[softpurple]{13.6044} & \databarRatio[softorange]{0.9906} & \databarSNR[softpurple]{17.7134} & \databarRatio[softorange]{0.9625} & \databarSNR[softpurple]{10.1550} & \databarRatio[softorange]{0.9531} & \databarSNR[softpurple]{12.3108} & \databarPSNR[softred]{26.98} \\
        \midrule[1.5pt]
        \multirow{3}{*}{\boldmath$\lambda_{\text{syn}}$} & \multicolumn{11}{c}{\textbf{Copy-Move}} \\
        \cmidrule(l){2-12}
        & \multicolumn{2}{c|}{\textbf{Patch Remove}} & \multicolumn{2}{c|}{\textbf{Gaussian Blur}} & \multicolumn{2}{c|}{\textbf{Gaussian Noise}} & \multicolumn{2}{c|}{\textbf{JPEG}} & \multicolumn{3}{c}{\textbf{No Distortion}} \\
        \cmidrule(l){2-12}
        & {$\textbf{SR}_\textbf{E} \uparrow$} & {\textbf{SNR} $\uparrow$} & {$\textbf{SR}_\textbf{E} \uparrow$} & {\textbf{SNR} $\uparrow$} & {$\textbf{SR}_\textbf{E} \uparrow$} & {\textbf{SNR} $\uparrow$} & {$\textbf{SR}_\textbf{E} \uparrow$} & {\textbf{SNR} $\uparrow$} & {$\textbf{SR}_\textbf{E} \uparrow$} & {\textbf{SNR} $\uparrow$} & {\textbf{PSNR} $\uparrow$} \\
        \midrule
        1     & \databarRatio[softorange]{1.0000} & \databarSNR[softpurple]{3.1048} & \databarRatio[softorange]{1.0000} & \databarSNR[softpurple]{-1.6017} & \databarRatio[softorange]{1.0000} & \databarSNR[softpurple]{5.0558} & \databarRatio[softorange]{1.0000} & \databarSNR[softpurple]{1.0511} & \databarRatio[softorange]{1.0000} & \databarSNR[softpurple]{1.1791} & \databarPSNR[softred]{32.38} \\
        10    & \databarRatio[softorange]{0.9969} & \databarSNR[softpurple]{3.4861} & \databarRatio[softorange]{0.9875} & \databarSNR[softpurple]{-1.6201} & \databarRatio[softorange]{0.9938} & \databarSNR[softpurple]{5.4827} & \databarRatio[softorange]{0.9500} & \databarSNR[softpurple]{1.2978} & \databarRatio[softorange]{0.9812} & \databarSNR[softpurple]{1.3087} & \databarPSNR[softred]{32.74} \\
        100   & \databarRatio[softorange]{0.9969} & \databarSNR[softpurple]{7.3545} & \databarRatio[softorange]{1.0000} & \databarSNR[softpurple]{3.3341} & \databarRatio[softorange]{0.9969} & \databarSNR[softpurple]{10.4121} & \databarRatio[softorange]{0.9969} & \databarSNR[softpurple]{5.2752} & \databarRatio[softorange]{0.9969} & \databarSNR[softpurple]{5.3398} & \databarPSNR[softred]{31.65} \\
        1000  & \databarRatio[softorange]{0.9938} & \databarSNR[softpurple]{13.5569} & \databarRatio[softorange]{1.0000} & \databarSNR[softpurple]{10.6662} & \databarRatio[softorange]{0.9938} & \databarSNR[softpurple]{17.0463} & \databarRatio[softorange]{0.9875} & \databarSNR[softpurple]{11.9624} & \databarRatio[softorange]{0.9906} & \databarSNR[softpurple]{11.7953} & \databarPSNR[softred]{28.60} \\
        10000 & \databarRatio[softorange]{0.9812} & \databarSNR[softpurple]{16.6613} & \databarRatio[softorange]{0.9938} & \databarSNR[softpurple]{14.0707} & \databarRatio[softorange]{0.9812} & \databarSNR[softpurple]{19.2736} & \databarRatio[softorange]{0.9750} & \databarSNR[softpurple]{14.8160} & \databarRatio[softorange]{0.9750} & \databarSNR[softpurple]{14.7377} & \databarPSNR[softred]{26.99} \\
        \bottomrule
        \bottomrule
    \end{tabular}%
}
\end{table*}

\begin{table*}[!t]
\centering
\caption{Quantitative comparison on the PASCAL VOC \citep{Dataset:PASCAL} dataset under splicing manipulation.}
\label{tab:pascal_splicing}

\resizebox{\textwidth}{!}{%
    \begin{tabular}{
        @{} c|c|
        c c | 
        c c | 
        c c | 
        c c | 
        c c      
        @{}
    }
        \toprule
        \toprule
        \multicolumn{2}{c|}{\multirow{3}{*}{\textbf{Method}}} & \multicolumn{10}{c}{\textbf{Localization}}  \\
        \cmidrule(l){3-12}
        \multicolumn{2}{c|}{} & \multicolumn{2}{c|}{\textbf{Patch Remove}} & \multicolumn{2}{c|}{\textbf{Gaussian Blur}} & \multicolumn{2}{c|}{\textbf{Gaussian Noise}} & \multicolumn{2}{c|}{\textbf{JPEG}} & \multicolumn{2}{c}{\textbf{No Distortion}} \\
        \cmidrule(l){3-12}
        \multicolumn{2}{c|}{} & {\textbf{F1} $\uparrow$} & {\textbf{AUC} $\uparrow$} & {\textbf{F1} $\uparrow$} & {\textbf{AUC} $\uparrow$} & {\textbf{F1} $\uparrow$} & {\textbf{AUC} $\uparrow$} & {\textbf{F1} $\uparrow$} & {\textbf{AUC} $\uparrow$} & {\textbf{F1} $\uparrow$} & {\textbf{AUC} $\uparrow$} \\
        \midrule
        \multirow{4}{*}{\rotatebox{90}{\textbf{Passive}}}
        & MVSS-Net \citep{PassiveMVSSNet}   
        & \databarRatio[softred]{0.5625} & \databarRatio[softblue]{0.8748} 
        & \databarRatio[softred]{0.8233} & \databarRatio[softblue]{0.9775} 
        & \databarRatio[softred]{0.5404} & \databarRatio[softblue]{0.8397} 
        & \databarRatio[softred]{0.5829}  & \databarRatio[softblue]{0.8617} 
        & \databarRatio[softred]{0.5942}  & \databarRatio[softblue]{0.8668} \\
        \cmidrule{2-12}
        & HiFiNet \citep{PassiveHiFiNet}   
        & \databarRatio[softred]{0.3915} & \databarRatio[softblue]{0.9024} 
        & \databarRatio[softred]{0.3531} & \databarRatio[softblue]{0.7933} 
        & \databarRatio[softred]{0.3364} & \databarRatio[softblue]{0.6970} 
        & \databarRatio[softred]{0.3397}  & \databarRatio[softblue]{0.7232} 
        & \databarRatio[softred]{0.3405}  & \databarRatio[softblue]{0.7231} \\
        \cmidrule{2-12}
        & RelayFormer \citep{PassiveRelayformer}   
        & \databarRatio[softred]{0.9586} & \databarRatio[softblue]{0.9978} 
        & \databarRatio[softred]{0.9731} & \databarRatio[softblue]{0.9992} 
        & \databarRatio[softred]{0.9549} & \databarRatio[softblue]{0.9962} 
        & \databarRatio[softred]{0.9554}  & \databarRatio[softblue]{0.9963} 
        & \databarRatio[softred]{0.9572}  & \databarRatio[softblue]{0.9965} \\
        \midrule
        \multirow{5}{*}{\rotatebox{90}{\textbf{Proactive}}}
        & Imuge+ \citep{ProactiveImmunePlus}     
        & \databarRatio[softred]{0.6190} & \databarRatio[softblue]{0.9744} 
        & \databarRatio[softred]{0.9777} & \databarRatio[softblue]{0.9995} 
        & \databarRatio[softred]{0.5614} & \databarRatio[softblue]{0.9405} 
        & \databarRatio[softred]{0.5350}  & \databarRatio[softblue]{0.9229} 
        & \databarRatio[softred]{0.5248}  & \databarRatio[softblue]{0.9198} \\
        \cmidrule{2-12}
        & EditGuard \citep{BaselineEditGuard} 
        & \databarRatio[softred]{0.3588} & \databarRatio[softblue]{0.7362} 
        & \databarRatio[softred]{0.8263} & \databarRatio[softblue]{0.9966} 
        & \databarRatio[softred]{0.0231} & \databarRatio[softblue]{0.3372} 
        & \databarRatio[softred]{0.0301}  & \databarRatio[softblue]{0.5494} 
        & \databarRatio[softred]{0.0150}  & \databarRatio[softblue]{0.4896} \\
        \cmidrule{2-12}
        & OmniGuard \citep{BaselineOmniGuard} 
        & \databarRatio[softred]{0.1326} & \databarRatio[softblue]{0.5833} 
        & \databarRatio[softred]{0.2069} & \databarRatio[softblue]{0.6629} 
        & \databarRatio[softred]{0.1547} & \databarRatio[softblue]{0.6033} 
        & \databarRatio[softred]{0.1725}  & \databarRatio[softblue]{0.6321} 
        & \databarRatio[softred]{0.1934}  & \databarRatio[softblue]{0.6495} \\
        \cmidrule{2-12}
        & SyndromeMark (Ours) 
        & \databarRatio[softred]{0.8589} & \databarRatio[softblue]{0.9821} 
        & \databarRatio[softred]{0.8936} & \databarRatio[softblue]{0.9972} 
        & \databarRatio[softred]{0.9320} & \databarRatio[softblue]{0.9986} 
        & \databarRatio[softred]{0.8566}  & \databarRatio[softblue]{0.9891} 
        & \databarRatio[softred]{0.9495}  & \databarRatio[softblue]{0.9983} \\
        \midrule[1.5pt]
        \multicolumn{2}{c|}{\multirow{3}{*}{\textbf{Method}}} & \multicolumn{10}{c}{\textbf{Reconstruction}} \\
        \cmidrule(l){3-12}
        \multicolumn{2}{c|}{} & \multicolumn{2}{c|}{\textbf{Patch Remove}} & \multicolumn{2}{c|}{\textbf{Gaussian Blur}} & \multicolumn{2}{c|}{\textbf{Gaussian Noise}} & \multicolumn{2}{c|}{\textbf{JPEG}} & \multicolumn{2}{c}{\textbf{No Distortion}} \\
        \cmidrule(l){3-12}
        \multicolumn{2}{c|}{} & \textbf{PSNR} $\uparrow$ & \textbf{LPIPS} $\downarrow$ & \textbf{PSNR} $\uparrow$ & \textbf{LPIPS} $\downarrow$ & \textbf{PSNR} $\uparrow$ & \textbf{LPIPS} $\downarrow$ & \textbf{PSNR} $\uparrow$ & \textbf{LPIPS} $\downarrow$ & \textbf{PSNR} $\uparrow$ & \textbf{LPIPS} $\downarrow$ \\
        \midrule
        \multicolumn{2}{c|}{Imuge+ \citep{ProactiveImmunePlus} }
        & \databarPSNR[softred]{13.44} & \databarRatio[softblue]{0.1633}
        & \databarPSNR[softred]{19.78} & \databarRatio[softblue]{0.1363}
        & \databarPSNR[softred]{14.12} & \databarRatio[softblue]{0.1607}
        & \databarPSNR[softred]{13.61} & \databarRatio[softblue]{0.1637}
        & \databarPSNR[softred]{13.48} & \databarRatio[softblue]{0.1649} \\
        \cmidrule{1-12}
        \multicolumn{2}{c|}{SyndromeMark (Ours)}
        & \databarPSNR[softred]{21.32} & \databarRatio[softblue]{0.1583}
        & \databarPSNR[softred]{23.05} & \databarRatio[softblue]{0.1418}
        & \databarPSNR[softred]{23.45} & \databarRatio[softblue]{0.1332}
        & \databarPSNR[softred]{22.59} & \databarRatio[softblue]{0.1515}
        & \databarPSNR[softred]{26.98} & \databarRatio[softblue]{0.1238} \\
        \bottomrule
        \bottomrule
    \end{tabular}%
}
\end{table*}

\begin{table*}[!t]
\centering
\caption{Quantitative comparison on the PASCAL VOC \citep{Dataset:PASCAL} dataset under copy-move manipulation.}
\label{tab:pascal_copy_move}

\resizebox{\textwidth}{!}{%
    \begin{tabular}{
        @{} c|c|
        c c | 
        c c | 
        c c | 
        c c | 
        c c      
        @{}
    }
        \toprule
        \toprule
        \multicolumn{2}{c|}{\multirow{3}{*}{\textbf{Method}}} & \multicolumn{10}{c}{\textbf{Localization}}  \\
        \cmidrule(l){3-12}
        \multicolumn{2}{c|}{} & \multicolumn{2}{c|}{\textbf{Patch Remove}} & \multicolumn{2}{c|}{\textbf{Gaussian Blur}} & \multicolumn{2}{c|}{\textbf{Gaussian Noise}} & \multicolumn{2}{c|}{\textbf{JPEG}} & \multicolumn{2}{c}{\textbf{No Distortion}} \\
        \cmidrule(l){3-12}
        \multicolumn{2}{c|}{} & {\textbf{F1} $\uparrow$} & {\textbf{AUC} $\uparrow$} & {\textbf{F1} $\uparrow$} & {\textbf{AUC} $\uparrow$} & {\textbf{F1} $\uparrow$} & {\textbf{AUC} $\uparrow$} & {\textbf{F1} $\uparrow$} & {\textbf{AUC} $\uparrow$} & {\textbf{F1} $\uparrow$} & {\textbf{AUC} $\uparrow$} \\
        \midrule
        \multirow{4}{*}{\rotatebox{90}{\textbf{Passive}}}
        & MVSS-Net \citep{PassiveMVSSNet}   
        & \databarRatio[softred]{0.5365} & \databarRatio[softblue]{0.8635} 
        & \databarRatio[softred]{0.7959} & \databarRatio[softblue]{0.9664} 
        & \databarRatio[softred]{0.5495} & \databarRatio[softblue]{0.8319} 
        & \databarRatio[softred]{0.5836}  & \databarRatio[softblue]{0.8556} 
        & \databarRatio[softred]{0.5780}  & \databarRatio[softblue]{0.8486} \\
        \cmidrule{2-12}
        & HiFiNet \citep{PassiveHiFiNet}   
        & \databarRatio[softred]{0.4272} & \databarRatio[softblue]{0.9080} 
        & \databarRatio[softred]{0.3519} & \databarRatio[softblue]{0.7809} 
        & \databarRatio[softred]{0.3398} & \databarRatio[softblue]{0.6708} 
        & \databarRatio[softred]{0.3500}  & \databarRatio[softblue]{0.7452} 
        & \databarRatio[softred]{0.3517}  & \databarRatio[softblue]{0.7325} \\
        \cmidrule{2-12}
        & RelayFormer \citep{PassiveRelayformer}   
        & \databarRatio[softred]{0.9418} & \databarRatio[softblue]{0.9957} 
        & \databarRatio[softred]{0.9646} & \databarRatio[softblue]{0.9990} 
        & \databarRatio[softred]{0.9436} & \databarRatio[softblue]{0.9958} 
        & \databarRatio[softred]{0.9391}  & \databarRatio[softblue]{0.9941} 
        & \databarRatio[softred]{0.9343}  & \databarRatio[softblue]{0.9936} \\
        \midrule
        \multirow{5}{*}{\rotatebox{90}{\textbf{Proactive}}}
        & Imuge+ \citep{ProactiveImmunePlus}     
        & \databarRatio[softred]{0.9042} & \databarRatio[softblue]{0.9942} 
        & \databarRatio[softred]{0.9787} & \databarRatio[softblue]{0.9997} 
        & \databarRatio[softred]{0.8749} & \databarRatio[softblue]{0.9893} 
        & \databarRatio[softred]{0.9245}  & \databarRatio[softblue]{0.9948} 
        & \databarRatio[softred]{0.9059}  & \databarRatio[softblue]{0.9930} \\
        \cmidrule{2-12}
        & EditGuard \citep{BaselineEditGuard} 
        & \databarRatio[softred]{0.5855} & \databarRatio[softblue]{0.8605} 
        & \databarRatio[softred]{0.8229} & \databarRatio[softblue]{0.9969} 
        & \databarRatio[softred]{0.4563} & \databarRatio[softblue]{0.7442} 
        & \databarRatio[softred]{0.4447}  & \databarRatio[softblue]{0.7960} 
        & \databarRatio[softred]{0.4396}  & \databarRatio[softblue]{0.7449} \\
        \cmidrule{2-12}
        & OmniGuard \citep{BaselineOmniGuard} 
        & \databarRatio[softred]{0.1164} & \databarRatio[softblue]{0.5757} 
        & \databarRatio[softred]{0.1883} & \databarRatio[softblue]{0.6659} 
        & \databarRatio[softred]{0.1628} & \databarRatio[softblue]{0.6181} 
        & \databarRatio[softred]{0.1595}  & \databarRatio[softblue]{0.6365} 
        & \databarRatio[softred]{0.1739}  & \databarRatio[softblue]{0.6490} \\
        \cmidrule{2-12}
        & SyndromeMark (Ours) 
        & \databarRatio[softred]{0.9063} & \databarRatio[softblue]{0.9878} 
        & \databarRatio[softred]{0.8912} & \databarRatio[softblue]{0.9941} 
        & \databarRatio[softred]{0.9401} & \databarRatio[softblue]{0.9989} 
        & \databarRatio[softred]{0.8915}  & \databarRatio[softblue]{0.9913} 
        & \databarRatio[softred]{0.9251}  & \databarRatio[softblue]{0.9984} \\
        \midrule[1.5pt]
        \multicolumn{2}{c|}{\multirow{3}{*}{\textbf{Method}}} & \multicolumn{10}{c}{\textbf{Reconstruction}} \\
        \cmidrule(l){3-12}
        \multicolumn{2}{c|}{} & \multicolumn{2}{c|}{\textbf{Patch Remove}} & \multicolumn{2}{c|}{\textbf{Gaussian Blur}} & \multicolumn{2}{c|}{\textbf{Gaussian Noise}} & \multicolumn{2}{c|}{\textbf{JPEG}} & \multicolumn{2}{c}{\textbf{No Distortion}} \\
        \cmidrule(l){3-12}
        \multicolumn{2}{c|}{} & \textbf{PSNR} $\uparrow$ & \textbf{LPIPS} $\downarrow$ & \textbf{PSNR} $\uparrow$ & \textbf{LPIPS} $\downarrow$ & \textbf{PSNR} $\uparrow$ & \textbf{LPIPS} $\downarrow$ & \textbf{PSNR} $\uparrow$ & \textbf{LPIPS} $\downarrow$ & \textbf{PSNR} $\uparrow$ & \textbf{LPIPS} $\downarrow$ \\
        \midrule
        \multicolumn{2}{c|}{Imuge+ \citep{ProactiveImmunePlus} }
        & \databarPSNR[softred]{18.24} & \databarRatio[softblue]{0.1414}
        & \databarPSNR[softred]{19.82} & \databarRatio[softblue]{0.1357}
        & \databarPSNR[softred]{18.26} & \databarRatio[softblue]{0.1409}
        & \databarPSNR[softred]{18.91} & \databarRatio[softblue]{0.1391}
        & \databarPSNR[softred]{18.61} & \databarRatio[softblue]{0.1398} \\
        \cmidrule{1-12}
        \multicolumn{2}{c|}{SyndromeMark (Ours)}
        & \databarPSNR[softred]{22.01} & \databarRatio[softblue]{0.1410}
        & \databarPSNR[softred]{22.93} & \databarRatio[softblue]{0.1419}
        & \databarPSNR[softred]{23.64} & \databarRatio[softblue]{0.1287}
        & \databarPSNR[softred]{22.83} & \databarRatio[softblue]{0.1427}
        & \databarPSNR[softred]{26.99} & \databarRatio[softblue]{0.1259} \\
        \bottomrule
        \bottomrule
    \end{tabular}%
}
\end{table*}

\begin{table*}[!t]
\centering
\caption{Quantitative comparison on the CelebA \citep{Dataset:CelebA} dataset under deepfake manipulation.}
\label{appx_tab:celebA_deepfake}

\resizebox{\textwidth}{!}{%
    \begin{tabular}{
        @{} c|c|
        c c | 
        c c | 
        c c | 
        c c | 
        c c      
        @{}
    }
        \toprule
        \toprule
        \multicolumn{2}{c|}{\multirow{3}{*}{\textbf{Method}}} & \multicolumn{10}{c}{\textbf{Localization}}  \\
        \cmidrule(l){3-12}
        \multicolumn{2}{c|}{} & \multicolumn{2}{c|}{\textbf{Patch Remove}} & \multicolumn{2}{c|}{\textbf{Gaussian Blur}} & \multicolumn{2}{c|}{\textbf{Gaussian Noise}} & \multicolumn{2}{c|}{\textbf{JPEG}} & \multicolumn{2}{c}{\textbf{No Distortion}} \\
        \cmidrule(l){3-12}
        \multicolumn{2}{c|}{} & {\textbf{F1} $\uparrow$} & {\textbf{AUC} $\uparrow$} & {\textbf{F1} $\uparrow$} & {\textbf{AUC} $\uparrow$} & {\textbf{F1} $\uparrow$} & {\textbf{AUC} $\uparrow$} & {\textbf{F1} $\uparrow$} & {\textbf{AUC} $\uparrow$} & {\textbf{F1} $\uparrow$} & {\textbf{AUC} $\uparrow$} \\
        \midrule
        \multirow{4}{*}{\rotatebox{90}{\textbf{Passive}}}
        & MVSS-Net \citep{PassiveMVSSNet}   
        & \databarRatio[softred]{0.2085} & \databarRatio[softblue]{0.8948} 
        & \databarRatio[softred]{0.1618} & \databarRatio[softblue]{0.8936} 
        & \databarRatio[softred]{0.1453} & \databarRatio[softblue]{0.8020} 
        & \databarRatio[softred]{0.1357}  & \databarRatio[softblue]{0.8651} 
        & \databarRatio[softred]{0.5101}  & \databarRatio[softblue]{0.9770} \\
        \cmidrule{2-12}
        & HiFiNet \citep{PassiveHiFiNet}   
        & \databarRatio[softred]{0.0636} & \databarRatio[softblue]{0.8545} 
        & \databarRatio[softred]{0.0384} & \databarRatio[softblue]{0.8575} 
        & \databarRatio[softred]{0.0447} & \databarRatio[softblue]{0.7676} 
        & \databarRatio[softred]{0.0186}  & \databarRatio[softblue]{0.6881} 
        & \databarRatio[softred]{0.1601}  & \databarRatio[softblue]{0.9572} \\
        \cmidrule{2-12}
        & RelayFormer \citep{PassiveRelayformer}   
        & \databarRatio[softred]{0.3001} & \databarRatio[softblue]{0.9714} 
        & \databarRatio[softred]{0.3221} & \databarRatio[softblue]{0.9637} 
        & \databarRatio[softred]{0.2676} & \databarRatio[softblue]{0.9612} 
        & \databarRatio[softred]{0.2828}  & \databarRatio[softblue]{0.9563} 
        & \databarRatio[softred]{0.4049}  & \databarRatio[softblue]{0.9733} \\
        \midrule
        \multirow{6}{*}{\rotatebox{90}{\textbf{Proactive}}}
        & Imuge+ \citep{ProactiveImmunePlus}     
        & \databarRatio[softred]{0.0260} & \databarRatio[softblue]{0.6567} 
        & \databarRatio[softred]{0.0481} & \databarRatio[softblue]{0.8523} 
        & \databarRatio[softred]{0.0088} & \databarRatio[softblue]{0.3843} 
        & \databarRatio[softred]{0.0339}  & \databarRatio[softblue]{0.7993} 
        & \databarRatio[softred]{0.0469}  & \databarRatio[softblue]{0.8084} \\
        \cmidrule{2-12}
        & EditGuard \citep{BaselineEditGuard} 
        & \databarRatio[softred]{0.0426} & \databarRatio[softblue]{0.7895} 
        & \databarRatio[softred]{0.0158} & \databarRatio[softblue]{0.5792} 
        & \databarRatio[softred]{0.1680} & \databarRatio[softblue]{0.8671} 
        & \databarRatio[softred]{0.1078}  & \databarRatio[softblue]{0.8746} 
        & \databarRatio[softred]{0.0967}  & \databarRatio[softblue]{0.9520} \\
        \cmidrule{2-12}
        & OmniGuard \citep{BaselineOmniGuard} 
        & \databarRatio[softred]{0.4099} & \databarRatio[softblue]{0.9807} 
        & \databarRatio[softred]{0.0508} & \databarRatio[softblue]{0.8252} 
        & \databarRatio[softred]{0.0174} & \databarRatio[softblue]{0.5619} 
        & \databarRatio[softred]{0.0243}  & \databarRatio[softblue]{0.6329} 
        & \databarRatio[softred]{0.5486}  & \databarRatio[softblue]{0.9978} \\
        \cmidrule{2-12}
        & RecoverMark~\citep{ProactiveRecoverMark} 
        & \databarRatio[softred]{0.5489} & \databarRatio[softblue]{0.9641} 
        & \databarRatio[softred]{0.5177} & \databarRatio[softblue]{0.9685} 
        & \databarRatio[softred]{0.7519} & \databarRatio[softblue]{0.9942} 
        & \databarRatio[softred]{0.7870}  & \databarRatio[softblue]{0.9933} 
        & \databarRatio[softred]{0.9746}  & \databarRatio[softblue]{0.9963} \\
        \cmidrule{2-12}
        & SyndromeMark (Ours) 
        & \databarRatio[softred]{0.5538} & \databarRatio[softblue]{0.9644} 
        & \databarRatio[softred]{0.5220} & \databarRatio[softblue]{0.9899} 
        & \databarRatio[softred]{0.4377} & \databarRatio[softblue]{0.9028} 
        & \databarRatio[softred]{0.4350}  & \databarRatio[softblue]{0.9901} 
        & \databarRatio[softred]{0.5057}  & \databarRatio[softblue]{0.9874} \\
        \midrule[1.5pt]
        \multicolumn{2}{c|}{\multirow{3}{*}{\textbf{Method}}} & \multicolumn{10}{c}{\textbf{Reconstruction}} \\
        \cmidrule(l){3-12}
        \multicolumn{2}{c|}{} & \multicolumn{2}{c|}{\textbf{Patch Remove}} & \multicolumn{2}{c|}{\textbf{Gaussian Blur}} & \multicolumn{2}{c|}{\textbf{Gaussian Noise}} & \multicolumn{2}{c|}{\textbf{JPEG}} & \multicolumn{2}{c}{\textbf{No Distortion}} \\
        \cmidrule(l){3-12}
        \multicolumn{2}{c|}{} & \textbf{PSNR} $\uparrow$ & \textbf{LPIPS} $\downarrow$ & \textbf{PSNR} $\uparrow$ & \textbf{LPIPS} $\downarrow$ & \textbf{PSNR} $\uparrow$ & \textbf{LPIPS} $\downarrow$ & \textbf{PSNR} $\uparrow$ & \textbf{LPIPS} $\downarrow$ & \textbf{PSNR} $\uparrow$ & \textbf{LPIPS} $\downarrow$ \\
        \midrule
        \multicolumn{2}{c|}{Imuge+ \citep{ProactiveImmunePlus} }
        & \databarPSNR[softred]{14.04} & \databarRatio[softblue]{0.0140}
        & \databarPSNR[softred]{12.11} & \databarRatio[softblue]{0.0150}
        & \databarPSNR[softred]{10.22} & \databarRatio[softblue]{0.0191}
        & \databarPSNR[softred]{10.87} & \databarRatio[softblue]{0.0164}
        & \databarPSNR[softred]{10.95} & \databarRatio[softblue]{0.0177} \\
        \cmidrule{1-12}
        \multicolumn{2}{c|}{RecoverMark~\citep{ProactiveRecoverMark}}
        & \databarPSNR[softred]{18.86} & \databarRatio[softblue]{0.1448}
        & \databarPSNR[softred]{22.48} & \databarRatio[softblue]{0.1428}
        & \databarPSNR[softred]{22.86} & \databarRatio[softblue]{0.1413}
        & \databarPSNR[softred]{22.38} & \databarRatio[softblue]{0.1417}
        & \databarPSNR[softred]{29.10} & \databarRatio[softblue]{0.0169} \\
        \cmidrule{1-12}
        \multicolumn{2}{c|}{SyndromeMark (Ours)}
        & \databarPSNR[softred]{23.76} & \databarRatio[softblue]{0.1479}
        & \databarPSNR[softred]{24.78} & \databarRatio[softblue]{0.1923}
        & \databarPSNR[softred]{25.67} & \databarRatio[softblue]{0.1483}
        & \databarPSNR[softred]{29.58} & \databarRatio[softblue]{0.0536}
        & \databarPSNR[softred]{32.85} & \databarRatio[softblue]{0.0252} \\
        \bottomrule
        \bottomrule
    \end{tabular}%
}
\end{table*}

\textbf{Robustness of the Algebraic Invariant Embedding.}
The foundation of our proactive paradigm relies on the continuous algebraic invariant. Operationally, the defender must reliably extract the watermark message $m$ for ownership verification, which serves as the prerequisite for retrieving the exact constraint target $G(m)$ and computing the subsequent continuous syndrome residual. Therefore, evaluating the robustness of this algebraic embedding under various distortions is critical.

As shown in Table~\ref{tab:root_trust_robustness}, the Success Rate of Extraction ($\text{SR}_\text{E}$) consistently exceeds $95\%$ under most adversarial distortions and manipulations. This high reliability shows that our algebraic invariant is intrinsically robust. Furthermore, the table illustrates a fundamental trade-off between the strength of the forensic spatial prior and the visual fidelity. Increasing the constraint weight $\lambda_{syn}$ significantly boosts the spatial Signal-to-Noise Ratio (SNR) in the syndrome domain (e.g., surging from $\sim 5$ dB to $>17$ dB), making tampering traces distinct from the background. However, enforcing stronger algebraic constraints naturally incurs a cost in visual fidelity, evidenced by the PSNR dropping from $>32$ dB to $\sim 26$ dB.

\begin{figure}[!t]
    \centering
    \includegraphics[width=0.8\linewidth]{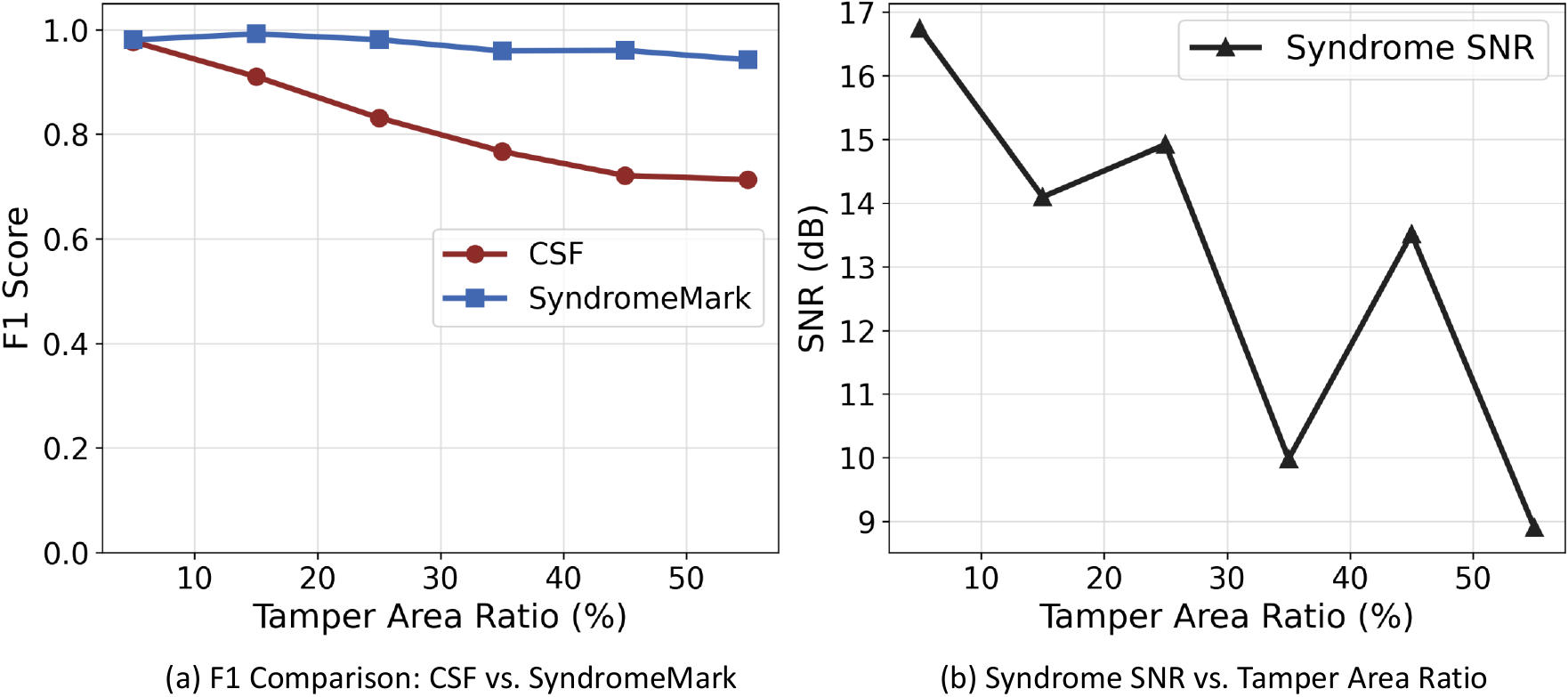}
    \caption{Impact of increasing manipulation area ratios on the localization performance and spatial syndrome SNR under copy-move manipulation.}
    \label{fig:phase1_verification}
    \vspace{-4mm}
\end{figure}

\textbf{Comprehensive Localization and Semantic Reconstruction.}

Tables \ref{tab:pascal_splicing} and \ref{tab:pascal_copy_move} detail the manipulation localization and content reconstruction performance on the PASCAL VOC dataset under splicing and copy-move manipulations, respectively.  To provide a complete and unified overview of all quantitative evaluations in a single section, Table~\ref{appx_tab:celebA_deepfake} is included to reproduce the CelebA deepfake results previously presented in the main text.

The quantitative results across these three tables align well with our qualitative observations. While most baselines perform well under no distortion, their performance degrades sharply under global distortions. For instance, under JPEG compression in Table~\ref{tab:pascal_splicing}, the localization F1-score of EditGuard falls to $0.0301$, whereas SyndromeMark maintains a robust score of $0.8566$. In Table~\ref{appx_tab:celebA_deepfake}, SyndromeMark reports moderate F1-scores ($\sim0.43-0.55$) but exceptionally high AUC scores. As detailed in Section~\ref{subsec:main_results}, this stems from the small spatial ratio of localized facial edits ($0.798\%$ average pixel area, where a $1.17\%$ background pixel FPR lowers precision) alongside $2$-pixel contour boundary errors ($34.4\%$ of misclassified pixels). The high AUC confirms that our syndrome prior consistently preserves the accurate probabilistic ranking of tampered versus untampered pixels. Regarding content reconstruction, SyndromeMark consistently outperforms reconstruction-capable frameworks in PSNR across different distortions. Under Gaussian noise (Table~\ref{tab:pascal_copy_move}), our method achieves a PSNR of $23.64$ dB compared to $18.26$ dB for Imuge+. Furthermore, against RecoverMark, which relies on the strict assumption of backgrounds, SyndromeMark achieves superior PSNR reconstruction (e.g., under JPEG compression, $29.58$ dB vs. $22.38$ dB, Table~\ref{appx_tab:celebA_deepfake}) while maintaining competitive perceptual LPIPS.


\textbf{Empirical Validation of Host Self-Interference and Neural Synergy.}
To empirically validate our architectural design choices, we examine the localization performance under monotonically increasing manipulation area ratios. As shown in Figure~\ref{fig:phase1_verification}, expanding the manipulation area inherently exacerbates internal self-interference, causing the spatial Syndrome SNR to degrade and the pure linear CSF's localization F1-score to decrease significantly. In contrast, SyndromeMark resolves this physical limitation (Curse 1) by employing the neural network as a non-linear solver. By effectively learning the structural differences between host texture leakage and actual malicious tampering, it maintains a robust F1-score ($\sim 0.93$) even at a $50\%$ tamper ratio.

\textbf{Watermark Payload and Extraction BER.} Table~\ref{appx_tab:ber_comparison} compares the watermark payload and extraction Bit Error Rate (BER) under composite content manipulations and distortions across proactive methods. SyndromeMark embeds $128$ raw binary bits without extra ECC and achieves the lowest average BER on PASCAL VOC ($4.746\%$) and Stable Diffusion ($3.210\%$).

\begin{table}[!t]
\centering
\caption{Comparison of binary watermark payload, bit rate (bpp at $256\times 256$), and extraction Bit Error Rate (BER, \%) under content manipulation followed by the five distortion conditions.}
\label{appx_tab:ber_comparison}
\renewcommand{\arraystretch}{1.15}
\setlength{\tabcolsep}{8pt}
\resizebox{\textwidth}{!}{%
{
\begin{tabular}{@{} l | c c | c c c @{}}
\toprule
\toprule
\textbf{Method} & \textbf{Binary Payload} $\uparrow$ & \textbf{Bit Rate (bpp)} $\uparrow$ & \textbf{PASCAL VOC BER} $\downarrow$ & \textbf{Stable Diffusion BER} $\downarrow$ & \textbf{CelebA BER} $\downarrow$ \\
\midrule
EditGuard~\citep{BaselineEditGuard} & 64 bits & 0.000977 & 25.876\% & 23.284\% & 21.376\% \\
OmniGuard~\citep{BaselineOmniGuard} & 100 bits & 0.001526 & 10.955\% & 5.251\% & 0.439\% \\
LIDMark~\citep{Wu_2026_CVPR} & 16 bits & 0.000244 & Not Applicable & Not Applicable & 2.565\% \\
\textbf{SyndromeMark (Ours)} & \textbf{128 bits} & \textbf{0.001953} & \textbf{4.746\%} & \textbf{3.210\%} & 2.194\% \\
\bottomrule
\bottomrule
\end{tabular}%
}
}
\end{table}

\textbf{Empirical Residual Energy Decomposition and Subspace Bounds.} To connect Theorem~\ref{thm:energy_bound} with practical deployment, we decompose the syndrome residual $s = HI_{atk} - G(m)$ on attacked images into three constituent terms: the embedding mismatch $HI_{wm} - G(m)$, the projected tampering $He_{tamper}$, and the projected distortion $He_{noise}$. As shown in Table~\ref{appx_tab:energy_decomposition}, the mean squared embedding mismatch energy remains on the order of $10^{-6}$ across all test sets, whereas the projected tampering and distortion energies are three orders of magnitude larger. Consequently, tampered blocks exhibit $13.55\text{--}17.26\times$ higher mean residual energy than untampered blocks, achieving raw block-level ROC-AUCs of $0.7234\text{--}0.9328$ without neural networks.

\begin{table}[!t]
\centering
\caption{Mean squared syndrome energy decomposition of $s = (HI_{wm} - G(m)) + He_{tamper} + He_{noise}$ averaged across distortions, alongside tampered-to-untampered block energy ratios and raw block-level ROC-AUC.}
\label{appx_tab:energy_decomposition}
\renewcommand{\arraystretch}{1.15}
\setlength{\tabcolsep}{6pt}
\resizebox{\textwidth}{!}{%
{
\begin{tabular}{@{} l | c c c c | c c @{}}
\toprule
\toprule
\textbf{Evaluation Test Set} & \textbf{Mismatch $\|HI_{wm}-G(m)\|_2^2$} $\downarrow$ & \textbf{Tampering $\|He_{tamper}\|_2^2$} $\uparrow$ & \textbf{Distortion $\|He_{noise}\|_2^2$} & \textbf{Total Residual $\|s\|_2^2$} & \textbf{Block Energy Ratio} $\uparrow$ & \textbf{Raw Block AUC} $\uparrow$ \\
\midrule
PASCAL VOC & $\mathbf{2.521 \times 10^{-6}}$ & $7.031 \times 10^{-3}$ & $3.925 \times 10^{-3}$ & $4.915 \times 10^{-3}$ & $17.26\times$ & 0.7234 \\
Stable Diffusion & $\mathbf{4.538 \times 10^{-6}}$ & $3.894 \times 10^{-3}$ & $2.646 \times 10^{-3}$ & $3.250 \times 10^{-3}$ & $16.94\times$ & 0.7613 \\
CelebA Deepfakes & $\mathbf{1.852 \times 10^{-6}}$ & $1.314 \times 10^{-4}$ & $7.704 \times 10^{-4}$ & $8.384 \times 10^{-4}$ & $13.55\times$ & 0.9328 \\
\bottomrule
\bottomrule
\end{tabular}%
}
}
\end{table}

\textbf{Fidelity-Matched Comparison.} In our primary benchmarks (Tables~\ref{tab:pascal_splicing}, \ref{tab:pascal_copy_move}, and~\ref{appx_tab:celebA_deepfake}), Phase~1 embedding trains at $\lambda_{syn} = 10000$, yielding a protected-image PSNR of $\sim 27$~dB as reported in Table~\ref{tab:root_trust_robustness}. This operating point deliberately prioritizes spatial syndrome SNR to maintain resilience under severe global distortions (e.g., JPEG quality factor $40$ and Gaussian noise $\sigma = 0.05$). To further verify robustness under matched protected-image fidelity, we evaluate a lower-constraint variant trained with $\lambda_{syn} = 100$ (keeping $\lambda_{fid} = 100$) against EditGuard~\citep{BaselineEditGuard} under its official default threshold ($0.40$). As shown in Table~\ref{appx_tab:fidelity_matched}, under comparable protected-image PSNR ($\sim 28\text{--}33$~dB across datasets), SyndromeMark achieves substantially better perceptual preservation while maintaining large localization F1 margins across PASCAL VOC ($0.7491$ vs.\ $0.2507$), Stable Diffusion ($0.7694$ vs.\ $0.1713$), and CelebA ($0.3022$ vs.\ $0.0862$).

\begin{table}[!t]
\centering
\caption{Localization comparison under matched protected-image fidelity between SyndromeMark ($\lambda_{syn}=100$) and EditGuard~\citep{BaselineEditGuard}. PSNR, LPIPS, and SSIM are measured between the protected watermarked image $I_{wm}$ and original image $I_{ori}$. Localization F1 is averaged across the five distortion conditions (with EditGuard evaluated at its official default threshold of $0.40$).}
\label{appx_tab:fidelity_matched}
\renewcommand{\arraystretch}{1.15}
\setlength{\tabcolsep}{8pt}
\resizebox{\textwidth}{!}{%
\begin{tabular}{@{} l | l | c c c | c @{}}
\toprule
\toprule
\textbf{Evaluation Test Set} & \textbf{Method} & \textbf{Protected PSNR} $\uparrow$ \textbf{(dB)} & \textbf{Protected LPIPS} $\downarrow$ & \textbf{Protected SSIM} $\uparrow$ & \textbf{Localization F1} $\uparrow$ \\
\midrule
\multirow{2}{*}{PASCAL VOC} & \textbf{SyndromeMark ($\lambda_{syn}=100$)} & 31.65 & \textbf{0.1572} & \textbf{0.8969} & \textbf{0.7491} \\
 & EditGuard~\citep{BaselineEditGuard} & \textbf{31.97} & 0.2953 & 0.8634 & 0.2507 \\
\midrule
\multirow{2}{*}{Stable Diffusion} & \textbf{SyndromeMark ($\lambda_{syn}=100$)} & 28.14 & \textbf{0.1469} & \textbf{0.8931} & \textbf{0.7694} \\
 & EditGuard~\citep{BaselineEditGuard} & \textbf{30.45} & 0.2273 & 0.8864 & 0.1713 \\
\midrule
\multirow{2}{*}{CelebA} & \textbf{SyndromeMark ($\lambda_{syn}=100$)} & \textbf{32.70} & \textbf{0.1822} & \textbf{0.8988} & \textbf{0.3022} \\
 & EditGuard~\citep{BaselineEditGuard} & 32.02 & 0.3761 & 0.8165 & 0.0862 \\
\bottomrule
\bottomrule
\end{tabular}%

}
\end{table}

\subsection{Robustness Against Adaptive Surrogate Attacks}
\label{subsec:appx_adaptive_attacks}

As mentioned in the threat model in Section~\ref{sec:threat_model}, following Kerckhoffs's principle, we evaluate SyndromeMark against a powerful adversary who knows the entire system architecture and training scheme, lacking only the secret weights of $H$ and $G$. The adversary mounts a \textit{Surrogate Transfer Attack}, training proxy models ($H_{surrogate}, G_{surrogate}$) to approximate the secret invariant and craft a null-space forgery (i.e., a tailored semantic manipulation $e_{forge}$ strictly satisfying $H e_{forge} = 0$) to evade detection. We evaluate this proxy training under two conditions. First, under unconstrained optimization, the neural networks tend to bypass the complex algebraic structure and trivially converge to near-zero weights. They exploit the trivial mathematical shortcut $H_{surrogate}I_{wm} \approx 0$ (where $G_{surrogate}(m) \to 0$), which effectively destroys any valid null space required for embedding realistic forgeries. To mount the strongest possible attack, the adversary then applies the strict orthogonal parameterization ($H_{surrogate}H_{surrogate}^\top = I_d$) to train a full-rank, non-collapsing surrogate. Subsequently, they apply a Projected Gradient Descent (PGD) attack \citep{madry2018towards} ($\ell_\infty \le 0.05$) to optimize an adversarial perturbation $\delta$, aiming to bypass detection locally by minimizing the surrogate residual $\|H_{surrogate}(I_{tamper} + \delta) - G_{surrogate}(m)\|_2^2 \to 0$.

As shown in Table~\ref{tab:adaptive_attack}, this adaptive attack fails to evade detection. For an untampered protected image, the syndrome residual energy is near-zero ($0.000003$). Once tampering is applied, this energy drastically spikes to $0.002475$. The attacker then uses PGD to hide these tampering traces based on their surrogate models. Although the optimization manages to slightly lower the residual energy on both the surrogate and true models (reducing it to roughly $0.001698$), this numerical reduction is practically insignificant. Because the forged residual is still orders of magnitude larger than the safe baseline ($0.000003$), the defender's system will confidently flag the image as manipulated. In a massive continuous space, the algebraic rules learned by the attacker's surrogate model are entirely different from the true secret keys (i.e., their valid subspaces are disjoint). Therefore, optimizing an image to trick the surrogate model provides no meaningful progress toward closing the massive gap to the true valid subspace, which confirms that without the exact cryptographic $H$ and $G$, crafting a valid continuous forgery is nearly impossible.

\begin{table}[t]
\centering
\caption{Syndrome Residual Energy under Constrained Adaptive Surrogate Attack (PGD \citep{madry2018towards}, $\epsilon=0.05$).}
\label{tab:adaptive_attack}
\resizebox{\textwidth}{!}{
\begin{tabular}{c|c|c}
\toprule\toprule
\multirow{2}{*}{Image State} & \multicolumn{2}{c}{Syndrome Residual Energy MSE($HI - G(m)$)$\downarrow$} \\ \cmidrule{2-3}
& Attacker ($H_{surrogate}, G_{surrogate}$) & Defender ($H, G$) \\
\midrule
Untampered Protected Image ($I_{wm}$) & $3.000 \times 10^{-6}$ & $3.000 \times 10^{-6}$ \\
Tampered Image ($I_{tamper}$) & $2.474 \times 10^{-3}$ & $2.475 \times 10^{-3}$ \\
\midrule
PGD Forged Tampered Image ($I_{forged}$) & $1.697 \times 10^{-3}$ & $1.698 \times 10^{-3}$ \\
\bottomrule\bottomrule
\end{tabular}
}
\end{table}

\section{Limitations \& Further Discussion}
\label{sec:limitation}

While CSF and SyndromeMark establish a foundation for proactive image forensics, bridging the gap between rigorous algebraic constraints and the high-dimensional nature of natural images leaves several open challenges for future exploration.

\noindent\textbf{Underdetermined Ambiguity in Large-Area Reconstruction.} First, although our framework accurately localizes extensive manipulations, reconstructing these massive tampered areas remains challenging. As formally stated by the Critical Rank Condition (Theorem~\ref{thm:rank}), large-scale edits render the linear system severely underdetermined. While RNet attempts to navigate this infinite null space via a neural network, the synthesized output is fundamentally a data-driven semantic approximation rather than a mathematically unique origin. Although the generated content is visually plausible, it naturally prioritizes semantic coherence over exact algebraic satisfaction. To achieve truly verifiable reconstruction, future research may move beyond feed-forward neural generation and instead integrate continuous syndrome equations as direct guidance scores within the iterative sampling process of diffusion models, ensuring the generated distribution inherently intersects with the target algebraic subspace.

\noindent\textbf{Challenge of Generative Regeneration Attacks.} Second, recent advancements in global watermark removal, particularly generative regeneration attacks \citep{zhao2024invisible, liu2025image}, pose a formidable challenge to the entire field of proactive image forensics. Because these attacks substantially destroy and resynthesize the pixel array while preserving high-level visual semantics, any defense relying on spatial-domain embedding can be bypassed. Consequently, our current spatial implementation of the algebraic invariant ($H I_{wm} = G(m)$) inherently shares this universal limitation, causing verifiable localization to fail under such semantic-level reconstruction. While defending against regeneration attacks remains an open problem across the literature, the theoretical framework of CSF provides a clear roadmap for future solutions. By elevating the CSF paradigm from the spatial pixel domain into a robust semantic latent space, future work could establish algebraic invariants that are intrinsically resilient to pixel-level resynthesis.

\noindent\textbf{Trade-off Between Algebraic Rigor and Visual Fidelity.} Finally, our empirical results reveal a fundamental trade-off between visual fidelity and the strength of the algebraic prior. Enforcing a more strict continuous syndrome constraint enhances the forensic signal-to-noise ratio against severe global distortions but inevitably introduces noticeable visual artifacts into the host image. Exploring spatially adaptive projection matrices, which dynamically adjust the algebraic constraint weight based on local texture complexity, could optimize this balance and facilitate practical deployment.

\end{document}